\documentclass[conference]{IEEEtran}
\IEEEoverridecommandlockouts
\usepackage[T1]{fontenc}   %
\DeclareMathAlphabet{\mathrm}{T1}{ptm}{m}{n}   %
\usepackage{cite}
\usepackage{amsmath,amssymb}
\usepackage{stmaryrd}
\usepackage{graphicx}
\usepackage{booktabs}
\usepackage{tabularx}
\usepackage{array}
\usepackage{xcolor}
\usepackage{pifont}
\usepackage{etoolbox}
\usepackage{tikz}
\usetikzlibrary{arrows.meta,positioning,fit,calc,backgrounds,shapes.geometric}
\usepackage[hidelinks]{hyperref}

\newcommand{\HED}{H--E--D}

\newcommand{\MainAllPairN}{50}
\newcommand{\MainHeldHedN}{50}
\newcommand{\MainHeldHedDone}{44}
\newcommand{\MainHeldHedBothPair}{19}
\newcommand{\MainHeldReactDone}{38}
\newcommand{\MainHeldReactBothPair}{14}
\newcommand{\MainHeldFloorDone}{35}
\newcommand{\MainHeldFloorBothPair}{10}
\newcommand{\MainHeldRulesDone}{31}
\newcommand{\MainHeldRulesBothPair}{6}
\newcommand{\MainHeldHedGDone}{48}
\newcommand{\MainHeldHedGBothPair}{23}
\newcommand{\MainHeldReactGDone}{41}
\newcommand{\MainHeldReactGBothPair}{16}

\newcommand{\HeldHedPairItwoB}{2}
\newcommand{\HeldHedWoneA}{5}
\newcommand{\HeldHedWtwoA}{5}
\newcommand{\HeldHedWtwoB}{5}
\newcommand{\HeldReactPairItwoB}{3}
\newcommand{\HeldReactWoneA}{3}
\newcommand{\HeldFloorIoneA}{5}
\newcommand{\HeldFloorIoneB}{3}
\newcommand{\HeldFloorItwoA}{5}
\newcommand{\HeldFloorItwoB}{5}
\newcommand{\HeldFloorWoneA}{2}
\newcommand{\HeldFloorWtwoA}{3}
\newcommand{\HeldFloorWtwoB}{2}
\newcommand{\HeldFloorWthreeB}{0}
\newcommand{\HeldRulesIoneA}{5}
\newcommand{\HeldRulesIoneB}{0}
\newcommand{\HeldRulesItwoA}{2}
\newcommand{\HeldRulesItwoB}{5}
\newcommand{\HeldHedGWoneA}{5}
\newcommand{\HeldHedGWtwoA}{4}
\newcommand{\HeldHedGWtwoB}{5}
\newcommand{\HeldReactGWoneA}{1}

\newcommand{\HeldUseHedCalls}{2.2}
\newcommand{\HeldUseHedOut}{2.0}
\newcommand{\HeldUseHedIn}{29}
\newcommand{\HeldUseHedModelS}{20}
\newcommand{\HeldUseHedCallS}{9.0}
\newcommand{\HeldUseReactCalls}{5.0}
\newcommand{\HeldUseReactOut}{0.7}
\newcommand{\HeldUseReactIn}{39}
\newcommand{\HeldUseReactModelS}{8}
\newcommand{\HeldUseReactCallS}{1.4}
\newcommand{\HeldUseHedGCalls}{2.3}
\newcommand{\HeldUseHedGOut}{1.9}
\newcommand{\HeldUseHedGIn}{22}
\newcommand{\HeldUseHedGModelS}{324}
\newcommand{\HeldUseHedGCallS}{137}
\newcommand{\HeldUseReactGCalls}{5.7}
\newcommand{\HeldUseReactGOut}{0.4}
\newcommand{\HeldUseReactGIn}{25}
\newcommand{\HeldUseReactGModelS}{201}
\newcommand{\HeldUseReactGCallS}{33}
\newcommand{\HeldPlaceHedDone}{1}
\newcommand{\HeldPlaceHedGDone}{5}
\newcommand{\HeldCauseAll}{8}
\newcommand{\HeldCauseUntested}{4}
\newcommand{\HeldCauseLapsed}{2}
\newcommand{\HeldCauseAssumed}{1}
\newcommand{\HeldCauseMisread}{1}

\newcommand{\TfoHedCalls}{2}
\newcommand{\TfoHedGo}{11.7}
\newcommand{\TfoHedEnd}{52.8}
\newcommand{\TfoReactCalls}{10}
\newcommand{\TfoTruckRefuted}{18.3}

\newcommand{\HeldMetHedDesigned}{30}
\newcommand{\HeldMetHedDesignedN}{40}
\newcommand{\HeldMetHedTime}{54.5}
\newcommand{\HeldMetHedOpposing}{11.5}
\newcommand{\HeldMetHedPerson}{3.0}
\newcommand{\HeldMetHedVehicle}{0.8}
\newcommand{\HeldMetHedOncoming}{5.8}
\newcommand{\HeldMetHedCollisions}{0}
\newcommand{\HeldMetReactDesigned}{25}
\newcommand{\HeldMetReactTime}{54.5}
\newcommand{\HeldMetReactOpposing}{13.2}
\newcommand{\HeldMetReactPerson}{2.1}
\newcommand{\HeldMetReactVehicle}{0.8}
\newcommand{\HeldMetReactOncoming}{5.8}
\newcommand{\HeldMetReactCollisions}{0}
\newcommand{\HeldMetFloorDesigned}{27}
\newcommand{\HeldMetFloorTime}{54.6}
\newcommand{\HeldMetFloorOpposing}{9.6}
\newcommand{\HeldMetFloorPerson}{2.2}
\newcommand{\HeldMetFloorVehicle}{0.8}
\newcommand{\HeldMetFloorOncoming}{5.8}
\newcommand{\HeldMetFloorCollisions}{0}
\newcommand{\HeldMetRulesDesigned}{24}
\newcommand{\HeldMetRulesTime}{59.9}
\newcommand{\HeldMetRulesOpposing}{6.0}
\newcommand{\HeldMetRulesPerson}{3.2}
\newcommand{\HeldMetRulesVehicle}{0.8}
\newcommand{\HeldMetRulesOncoming}{4.2}
\newcommand{\HeldMetRulesCollisions}{0}
\newcommand{\HeldMetHedGDesigned}{33}
\newcommand{\HeldMetHedGTime}{54.8}
\newcommand{\HeldMetHedGOpposing}{12.0}
\newcommand{\HeldMetHedGPerson}{3.2}
\newcommand{\HeldMetHedGVehicle}{0.8}
\newcommand{\HeldMetHedGOncoming}{5.8}
\newcommand{\HeldMetHedGCollisions}{0}
\newcommand{\HeldMetReactGDesigned}{24}
\newcommand{\HeldMetReactGTime}{54.6}
\newcommand{\HeldMetReactGOpposing}{13.9}
\newcommand{\HeldMetReactGPerson}{2.1}
\newcommand{\HeldMetReactGVehicle}{0.8}
\newcommand{\HeldMetReactGOncoming}{5.8}
\newcommand{\HeldMetReactGCollisions}{0}
\newcommand{\HeldHaltHedDoneSMax}{1.0}
\newcommand{\HeldHaltOthersSMin}{14.6}
\newcommand{\HeldHaltOthersSMax}{15.6}
\newcommand{\HeldBothHedReactA}{54.5}
\newcommand{\HeldBothHedReactB}{54.0}

\definecolor{ink}{HTML}{173B57}
\definecolor{cin}{HTML}{C2477A}\definecolor{cinbg}{HTML}{FBE6EF}
\definecolor{cllm}{HTML}{2F6DB5}\definecolor{cllmbg}{HTML}{E4EEF9}
\definecolor{chrn}{HTML}{D9822B}\definecolor{chrnbg}{HTML}{FCEFE0}
\definecolor{cctl}{HTML}{2E8B57}\definecolor{cctlbg}{HTML}{E4F3EA}
\definecolor{cdat}{HTML}{66717C}\definecolor{cdatbg}{HTML}{F1F3F5}
\definecolor{stConf}{HTML}{0F6E6E}\definecolor{stSupp}{HTML}{9FD6D2}\definecolor{stWeak}{HTML}{F2C14E}
\definecolor{stRef}{HTML}{C0392B}\definecolor{stDef}{HTML}{D5D9DE}

\usepackage{algorithm}
\usepackage{algpseudocode}
\algrenewcommand\algorithmicindent{1.1em}
\algrenewcommand{\algorithmiccomment}[1]{\hfill\textcolor{cdat}{$\triangleright$ #1}}
\renewcommand{\HED}{HED}   %

\begin{document}

\title{Reasoning in Motion:\\A Hypothesis--Evidence--Decision Harness for\\LLM-Guided Recovery from Driving Disruptions}

\author{\IEEEauthorblockN{Xianyue Peng, Shenyang Chen, Michael Zhang}
\IEEEauthorblockA{University of California, Davis}}

\maketitle

\begin{abstract}
Autonomous vehicles may stall at traffic disruptions such as crashes, work zones, and temporary traffic control. Large language models (LLMs) can interpret these disruptions and propose recovery strategies, but existing LLM agents typically need another model call to re-examine an interpretation as the scene evolves. We present the Hypothesis--Evidence--Decision (\HED) harness, which separates interpretation from monitoring: the LLM interprets the scene, while the harness, the runtime that connects the model to observations and actions, continuously checks that interpretation against new observations without calling the model. The LLM proposes hypotheses about the scene, states which observations would support or refute them, and links each candidate decision to the hypotheses it assumes. The harness evaluates these hypotheses throughout the recovery, updates its decision when an assumed hypothesis is refuted, and calls the LLM again only when new interpretation is needed. In closed-loop simulation of traffic disruptions, \HED{} completes \MainHeldHedDone{} of \MainHeldHedN{} runs, whereas a ReAct agent using the same model completes \MainHeldReactDone{} and needs more than twice as many model calls.
Project page: {\footnotesize\texttt{https://xypeng12.github.io/reasoning-in-motion/}}
\end{abstract}

\section{Introduction}
\begin{figure*}[t]
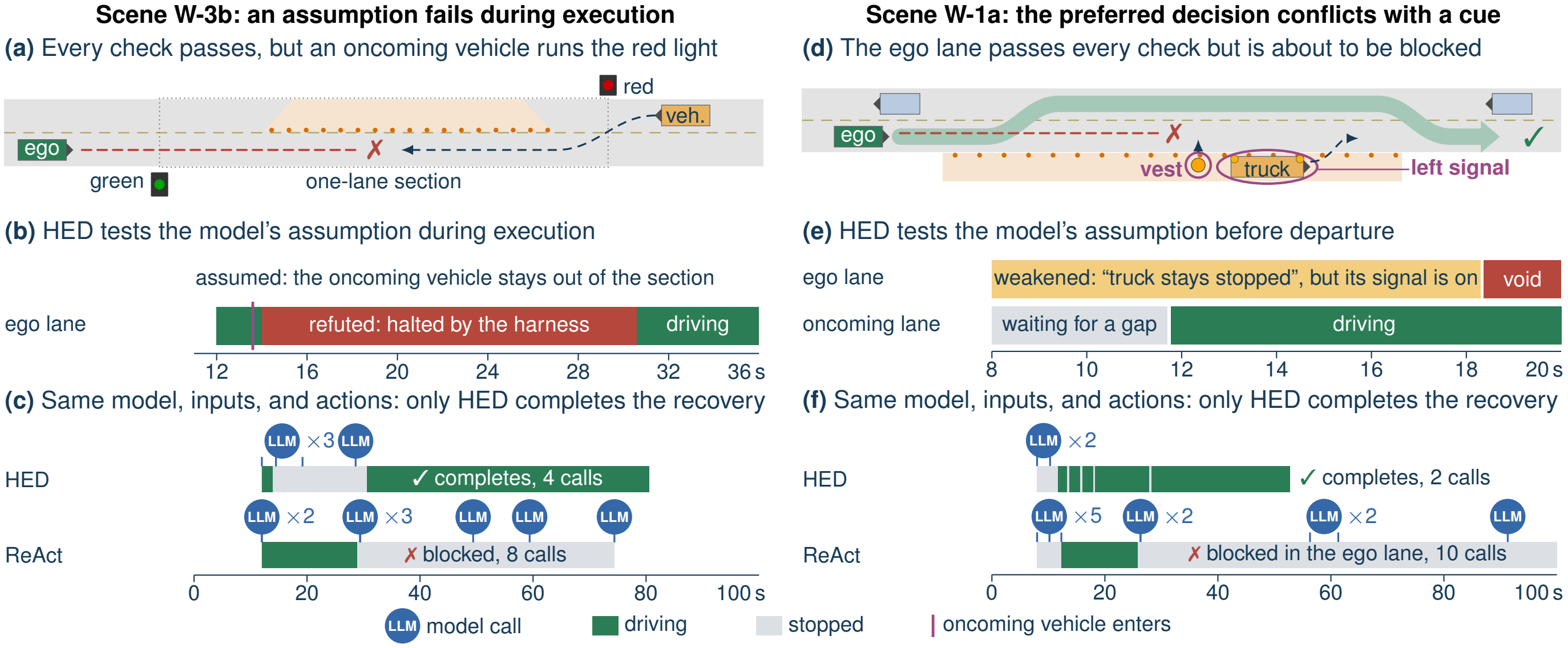

\centering
\begin{minipage}[t]{0.49\textwidth}\centering
{\footnotesize\sffamily\bfseries Scene W-3b: an assumption fails during execution}\\[1.2mm]
\input{fig_schematic_defs.tex}
\input{tables/v28_teaser_macros.tex}
\begin{tikzpicture}[x=1mm, y=1mm, every node/.style={text=ink},
  pl/.style={font=\footnotesize\sffamily, text=ink, anchor=south west, inner sep=0pt},
  segl/.style={font=\scriptsize\sffamily, text=ink, inner sep=0.3pt},
  rowl/.style={font=\scriptsize\sffamily, text=ink, anchor=west, inner sep=0pt, align=left}]
\node[pl] at (0,61.6) {\textbf{(a)} Every check passes, but an oncoming vehicle runs the red light};
\begin{scope}[shift={(0,45.6)}]
\fill[black!11] (0,3.8) rectangle (88,11.8);
\draw[white, line width=0.6pt] (0,3.8) -- (88,3.8); \draw[white, line width=0.6pt] (0,11.8) -- (88,11.8);
\draw[yellow!60!black, line width=0.4pt, dash pattern=on 1.3mm off 0.9mm] (0,7.8) -- (88,7.8);
\fill[workc] (30,7.95) -- (33.5,11.7) -- (60,11.7) -- (63.5,7.95) -- cycle;\scCones{31}{33}{63}{8.1}
\draw[black!50, line width=0.4pt, densely dotted] (18,3.8) rectangle (70,11.8);
\node[lab, anchor=north] at (44,3.3) {one-lane section};
\draw[bad] (9,5.8) -- (41,5.8);\scBad{(43,5.9)}
\draw[mov] (75.5,9.8) to[out=180,in=0] (64,5.8) -- (46,5.8);
\fill[black!80, rounded corners=0.3pt] (17.0,0.4) rectangle (19.0,3.2);\fill[green!65!black] (18,1.8) circle (0.6);
\node[lab, anchor=east] at (16.4,1.8) {green};
\fill[black!80, rounded corners=0.3pt] (69.0,12.1) rectangle (71.0,14.5);\fill[red!80!black] (70,13.3) circle (0.6);
\node[lab, anchor=west] at (71.6,13.2) {red};
\scVeh{79}{9.8}{5.6}{actc}{-1}\node[lab] at (79,9.8) {veh.};
\scEgo{4.4}{5.8}
\end{scope}
\newcommand{\tb}[1]{22+(#1-11)*2.62}
\pgfmathsetmacro{\xE}{\tb{36}}
\node[pl] at (0,40.4) {\textbf{(b)} \HED{} tests the model's assumption during execution};
\node[segl, anchor=west] at (22,36.4) {assumed: the oncoming vehicle stays out of the section};
\node[rowl] at (0,31) {ego lane};
\fill[cctl] ({\tb{\TfwHedGo}},28.8) rectangle ({\tb{\TfwVoid}},33.2);
\fill[stRef] ({\tb{\TfwVoid}},28.8) rectangle ({\tb{\TfwAgain}},33.2);
\node[segl, text=white] at ({(\tb{\TfwVoid}+\tb{\TfwAgain})/2},31) {refuted: halted by the harness};
\fill[cctl] ({\tb{\TfwAgain}},28.8) rectangle (\xE,33.2);
\node[segl, text=white] at ({(\tb{\TfwAgain}+\xE)/2},31) {driving};
\draw[cin, line width=0.9pt] ({\tb{\TfwEnter}},28.2) -- ({\tb{\TfwEnter}},33.8);
\draw[ink, line width=0.4pt] (22,27.8) -- (\xE,27.8);
\foreach \t in {12,16,...,32} {\draw[ink, line width=0.4pt] ({\tb{\t}},27.8) -- ++(0,-0.8) node[below, font=\scriptsize\sffamily, inner sep=0.8pt] {\t};}
\node[font=\scriptsize\sffamily, anchor=north east, inner sep=0.8pt] at (88.6,27) {36\,s};
\newcommand{\tc}[1]{22+(#1)*0.655}
\node[pl] at (0,20.8) {\textbf{(c)} Same model, inputs, and actions: only \HED{} completes the recovery};
\newcommand{\twait}[2]{\fill[stDef] ({\tc{#1}},\yy-1.5) rectangle ({\tc{#2}},\yy+1.5);}
\newcommand{\tdrive}[2]{\fill[cctl] ({\tc{#1}},\yy-1.5) rectangle ({\tc{#2}},\yy+1.5);}
\newcommand{\llmcircle}[2]{\fill[cllm] (#1,#2) circle (2.05);\node[text=white, inner sep=0pt, font=\fontsize{4.6}{4.6}\selectfont\sffamily\bfseries] at (#1,#2) {LLM};}
\newcommand{\callflush}{\ifnum\cgN>0
  \pgfmathsetmacro{\cgX}{(\tc{\cgA}+\tc{\cgB})/2}\llmcircle{\cgX}{\yy+4.45}
  \ifnum\cgN>1 \node[segl, text=cllm, anchor=west] at (\cgX+2.4,\yy+4.45) {$\times$\cgN};\fi\fi\gdef\cgN{0}}
\newcommand{\tcall}[2]{\pgfmathsetmacro{\cgGap}{\cgN>0 ? #1-\cgB : 0}\ifdim\cgGap pt>6pt \callflush\fi
  \ifnum\cgN=0 \gdef\cgA{#1}\fi \gdef\cgB{#1}\pgfmathtruncatemacro{\cgT}{\cgN+1}\global\let\cgN\cgT
  \draw[cllm, line width=0.6pt] ({\tc{#1}},\yy+1.5) -- ++(0,1.1);}
\gdef\cgN{0}\gdef\cgA{0}\gdef\cgB{0}
\def\yy{13.2}\node[rowl] at (0,\yy) {\HED};
\input{figures/v28_teaser_hed.tex}\callflush
\node[segl, text=white] at ({(\tc{\TfwAgain}+\tc{\TfwHedEnd})/2},\yy) {\ding{51} completes, \TfwHedCalls{} calls};
\def\yy{4.4}\node[rowl] at (0,\yy) {ReAct};
\input{figures/v28_teaser_react.tex}\callflush
\node[segl] at ({(\tc{\TfwReactStop}+\tc{\TfwReactEnd})/2},\yy) {\textcolor{stRef}{\ding{55}} blocked, \TfwReactCalls{} calls};
\draw[ink, line width=0.4pt] (22,2.1) -- (87.5,2.1);
\foreach \t in {0,20,...,80} {\draw[ink, line width=0.4pt] ({\tc{\t}},2.1) -- ++(0,-0.8) node[below, font=\scriptsize\sffamily, inner sep=0.8pt] {\t};}
\node[font=\scriptsize\sffamily, anchor=north east, inner sep=0.8pt] at (88.6,1.3) {100\,s};
\end{tikzpicture}
\end{minipage}\hfill
\begin{minipage}[t]{0.49\textwidth}\centering
{\footnotesize\sffamily\bfseries Scene W-1a: the preferred decision conflicts with a cue}\\[1.2mm]
\input{fig_schematic_defs.tex}
\begin{tikzpicture}[x=1mm, y=1mm, every node/.style={text=ink},
  pl/.style={font=\footnotesize\sffamily, text=ink, anchor=south west, inner sep=0pt},
  segl/.style={font=\scriptsize\sffamily, text=ink, inner sep=0.3pt},
  rowl/.style={font=\scriptsize\sffamily, text=ink, anchor=west, inner sep=0pt, align=left}]
\node[pl] at (0,61.6) {\textbf{(d)} The ego lane passes every check but is about to be blocked};
\begin{scope}[shift={(0,47.2)}]
\scWoneBase{1.419}\draw[white, line width=0.6pt] (0,11.4) -- (88,11.4);
\scWoneOutcome{1.419}{0}\scWoneActors{1.419}{0}{truck}\scWoneCues{1.419}{0}{vest}{left signal}
\scEgo{4.6*1.419}{5.7}
\end{scope}
\newcommand{\tb}[1]{22+(#1-8)*5.5}
\pgfmathsetmacro{\xG}{\tb{\TfoHedGo}}\pgfmathsetmacro{\xR}{\tb{\TfoTruckRefuted}}\pgfmathsetmacro{\xE}{\tb{20}}
\begin{scope}[yshift=-1.4mm]
\node[pl] at (0,41.8) {\textbf{(e)} \HED{} tests the model's assumption before departure};
\node[rowl] at (0,37.8) {ego lane};
\fill[stWeak] (22,35.6) rectangle (\xR,40);
\node[segl] at ({(22+\xR)/2},37.8) {weakened: ``truck stays stopped'', but its signal is on};
\fill[stRef] (\xR+0.4,35.6) rectangle (\xE,40);
\node[segl, text=white] at ({(\xR+\xE)/2+0.2},37.8) {void};
\node[rowl] at (0,32.4) {oncoming lane};
\fill[stDef] (22,30.2) rectangle (\xG,34.6);
\node[segl] at ({(22+\xG)/2},32.4) {waiting for a gap};
\fill[cctl] (\xG+0.4,30.2) rectangle (\xE,34.6);
\node[segl, text=white] at ({(\xG+\xE)/2},32.4) {driving};
\draw[ink, line width=0.4pt] (22,29.4) -- (\xE,29.4);
\foreach \t in {8,10,...,18} {\draw[ink, line width=0.4pt] ({\tb{\t}},29.4) -- ++(0,-0.8) node[below, font=\scriptsize\sffamily, inner sep=0.8pt] {\t};}
\node[font=\scriptsize\sffamily, anchor=north east, inner sep=0.8pt] at (88.6,28.6) {20\,s};
\end{scope}
\newcommand{\tc}[1]{22+(#1)*0.655}
\node[pl] at (0,20.8) {\textbf{(f)} Same model, inputs, and actions: only \HED{} completes the recovery};
\newcommand{\twait}[2]{\fill[stDef] ({\tc{#1}},\yy-1.5) rectangle ({\tc{#2}},\yy+1.5);}
\newcommand{\tdrive}[2]{\fill[cctl] ({\tc{#1}},\yy-1.5) rectangle ({\tc{#2}},\yy+1.5);}
\newcommand{\llmcircle}[2]{\fill[cllm] (#1,#2) circle (2.05);\node[text=white, inner sep=0pt, font=\fontsize{4.6}{4.6}\selectfont\sffamily\bfseries] at (#1,#2) {LLM};}
\newcommand{\callflush}{\ifnum\cgN>0
  \pgfmathsetmacro{\cgX}{(\tc{\cgA}+\tc{\cgB})/2}\llmcircle{\cgX}{\yy+4.45}
  \ifnum\cgN>1 \node[segl, text=cllm, anchor=west] at (\cgX+2.4,\yy+4.45) {$\times$\cgN};\fi\fi\gdef\cgN{0}}
\newcommand{\tcall}[2]{\pgfmathsetmacro{\cgGap}{\cgN>0 ? #1-\cgB : 0}\ifdim\cgGap pt>6pt \callflush\fi
  \ifnum\cgN=0 \gdef\cgA{#1}\fi \gdef\cgB{#1}\pgfmathtruncatemacro{\cgT}{\cgN+1}\global\let\cgN\cgT
  \draw[cllm, line width=0.6pt] ({\tc{#1}},\yy+1.5) -- ++(0,1.1);}
\gdef\cgN{0}\gdef\cgA{0}\gdef\cgB{0}
\def\yy{13.2}\node[rowl] at (0,\yy) {\HED};
\input{figures/v21_teaser_hed.tex}\callflush
\node[segl, anchor=west] at ({\tc{\TfoHedEnd}+1},\yy) {\textcolor{cctl}{\ding{51}} completes, \TfoHedCalls{} calls};
\def\yy{4.4}\node[rowl] at (0,\yy) {ReAct};
\input{figures/v21_teaser_react.tex}\callflush
\node[segl] at ({\tc{63}},\yy) {\textcolor{stRef}{\ding{55}} blocked in the ego lane, \TfoReactCalls{} calls};
\draw[ink, line width=0.4pt] (22,2.1) -- (87.5,2.1);
\foreach \t in {0,20,...,80} {\draw[ink, line width=0.4pt] ({\tc{\t}},2.1) -- ++(0,-0.8) node[below, font=\scriptsize\sffamily, inner sep=0.8pt] {\t};}
\node[font=\scriptsize\sffamily, anchor=north east, inner sep=0.8pt] at (88.6,1.3) {100\,s};
\end{tikzpicture}
\end{minipage}
\par\vspace{0.6mm}
{\input{fig_schematic_defs.tex}%
\begin{tikzpicture}[x=1mm, y=1mm, every node/.style={text=ink}, font=\scriptsize\sffamily]
\fill[cllm] (0,1) circle (2.05);\node[text=white, inner sep=0pt, font=\fontsize{4.6}{4.6}\selectfont\sffamily\bfseries] at (0,1) {LLM};
\node[anchor=west, inner sep=0.8pt] at (2.4,1) {model call};
\fill[cctl] (22,-0.1) rectangle ++(3,2.2);\node[anchor=west, inner sep=0.8pt] at (25.4,1) {driving};
\fill[stDef] (41,-0.1) rectangle ++(3,2.2);\node[anchor=west, inner sep=0.8pt] at (44.4,1) {stopped};
\draw[cin, line width=0.9pt] (61.5,-0.3) -- (61.5,2.3);\node[anchor=west, inner sep=0.8pt] at (62.3,1) {oncoming vehicle enters};
\end{tikzpicture}}
\caption{Two scenes in which \HED{} completes the recovery and ReAct, with the same model, is blocked. \emph{W-3b:} (a)~The ego vehicle has a green signal at a one-lane section of a work zone, and every check passes. After the ego vehicle starts, an oncoming vehicle runs the red light. (b)~The model assumes that the oncoming vehicle stays out of the section and states the observation that would refute this assumption. When the oncoming vehicle enters, the harness halts the ego vehicle before the model is called again. The model then revises its hypotheses while the ego vehicle is stopped, and the ego vehicle proceeds after the section has cleared. (c)~ReAct is not called again until the two vehicles are stopped head-to-head. \emph{W-1a:} (d)~A worker, recognizable by the high-visibility vest, and a truck with its left turn signal on are about to enter the ego lane. (e)~The model initially prefers the ego lane, assuming that the truck stays stopped, and states that the truck's signal should then be off. The signal is on, so \HED{} ranks the ego lane below the oncoming lane; when the truck moves, the assumption is refuted and the ego-lane decision becomes void. (f)~\HED{} passes during a gap in oncoming traffic. ReAct selects the ego lane, which passes every check, and is blocked.}
\label{fig:teaser}
\end{figure*}

Autonomous vehicles handle routine traffic increasingly well, but disruptions such as crashes, work zones, and temporary traffic control~\cite{fhwa_incident,mutcd} present a major challenge~\cite{interplan}. A vehicle that stalls in such a situation disrupts traffic and may require costly remote intervention~\cite{stucksolver}. A central difficulty in recovering from these disruptions is uncertainty, particularly regarding the intentions of other road users and the availability of the road, both of which may change as the scene evolves. Recovery thus requires sequential decision-making under partial observability~\cite{ong_momdp}.

Large language models (LLMs) can reason about this uncertainty by interpreting complex driving situations~\cite{agent_driver,alpamayo}, and recent systems use them to recover stalled vehicles~\cite{stucksolver} or to intervene when the driving policy fails~\cite{autoagent0}. However, existing agents re-examine an interpretation only by calling the model again, after each action~\cite{react} or at fixed intervals~\cite{rosedrive}. While an action is being executed, or if the model overlooks a relevant observation, the agent continues to act on an interpretation that no longer holds. For instance, on the left of Fig.~\ref{fig:teaser}, an agent directs the ego vehicle into a one-lane section of a work zone on a green signal. An oncoming vehicle then runs the red light, but the agent is not called again until the ego vehicle is blocked.

Runtime monitors add checks during execution: they detect violations of model-generated constraints~\cite{doremi,codeasmonitor} or anomalous observations~\cite{aesop}. These checks mainly concern the execution of an action, not the interpretation that motivated it, so an invalid interpretation may go undetected until the maneuver itself fails.

\begin{figure*}[t]
\centering
\input{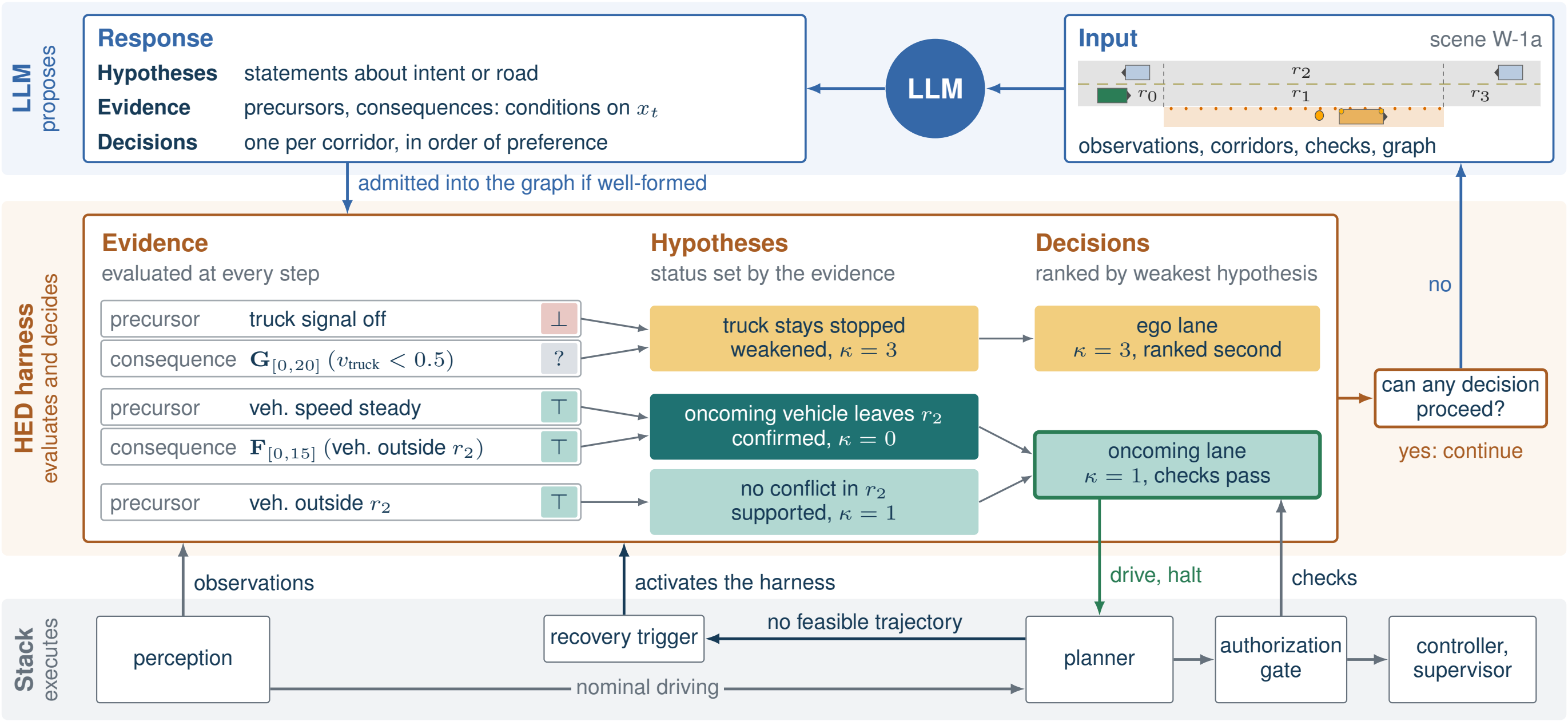}
\begin{tikzpicture}[x=1mm, y=1mm, every node/.style={font=\scriptsize\sffamily, text=ink},
  lane/.style={font=\footnotesize\sffamily\bfseries, rotate=90, align=center, inner sep=0pt},
  ttl/.style={font=\footnotesize\sffamily\bfseries, anchor=base west, inner sep=0pt},
  note/.style={text=cdat, anchor=base west, inner sep=0pt},
  tx/.style={anchor=base west, inner sep=0pt},
  hyp/.style={rounded corners=1.5pt, align=center, minimum width=38mm, minimum height=7.6mm, inner sep=0.5pt},
  dec/.style={rounded corners=1.5pt, align=center, minimum width=33mm, minimum height=7.6mm, inner sep=0.5pt},
  val/.style={rounded corners=0.8pt, minimum width=4.2mm, minimum height=3.6mm, inner sep=0pt},
  chip/.style={rounded corners=0.8pt, inner sep=0pt, minimum height=3.8mm, minimum width=20.5mm},
  blk/.style={draw=cdat, fill=white, rounded corners=1pt, align=center, minimum height=10mm, inner sep=1.5pt},
  oarr/.style={-{Latex[length=1.7mm]}, line width=0.9pt, draw=chrn},
  barr/.style={-{Latex[length=1.7mm]}, line width=0.9pt, draw=cllm},
  karr/.style={-{Latex[length=1.7mm]}, line width=0.9pt, draw=cdat},
  garr/.style={-{Latex[length=1.7mm]}, line width=0.9pt, draw=cctl},
  tarr/.style={-{Latex[length=1.7mm]}, line width=0.9pt, draw=ink},
  edge/.style={-{Latex[length=1.3mm]}, line width=0.6pt, draw=cdat},
  elab/.style={inner sep=0.8pt, align=center}]
\fill[cllmbg!60, rounded corners=2pt] (0,63) rectangle (181,83);
\fill[chrnbg!65, rounded corners=2pt] (0,19) rectangle (181,60);
\fill[cdatbg, rounded corners=2pt] (0,0) rectangle (181,14);
\node[lane, text=cllm] at (4,73) {LLM\\[-1pt]{\scriptsize\mdseries proposes}};
\node[lane, text=chrn] at (4,39.5) {\HED{} harness\\[-1pt]{\scriptsize\mdseries evaluates and decides}};
\node[lane, text=cdat] at (4,7) {Stack\\[-1pt]{\scriptsize\mdseries executes}};
\draw[draw=cllm, fill=white, rounded corners=1.5pt, line width=0.7pt] (123,64.5) rectangle (179.5,81.5);
\node[ttl, text=cllm] at (124.5,77.9) {Input};
\node[note, anchor=base east] at (178.3,77.9) {scene W-1a};
\begin{scope}[shift={(124.5,68.2)}, x=0.608mm, y=0.7mm]
\scWoneBase{1.419}\scWoneActors{1.419}{0}{}\scVeh{4.6*1.419}{5.7}{5.6}{egoc}{1}
\foreach \x in {11.5,49} {\draw[black!55, line width=0.3pt, dash pattern=on 0.5mm off 0.4mm] ({\x*1.419},3.8) -- ({\x*1.419},11.4);}
\foreach \x/\y/\k in {9.4/5.7/0, 30/5.7/1, 30/9.5/2, 54/5.7/3} {\node[font=\tiny, inner sep=0pt, text=black!85] at ({\x*1.419},\y) {$r_\k$};}
\end{scope}
\node[tx] at (124.5,65.6) {observations, corridors, checks, graph};
\node[circle, fill=cllm, minimum size=11.5mm, inner sep=0pt, font=\small\sffamily\bfseries, text=white] (llm) at (108,73) {LLM};   %
\draw[draw=cllm, fill=white, rounded corners=1.5pt, line width=0.7pt] (9.5,64.5) rectangle (93,81.5);
\node[ttl, text=cllm] at (11,77.9) {Response};
\foreach \y/\k/\v in {74/{Hypotheses}/{statements about intent or road}, 70/{Evidence}/{precursors, consequences: conditions on $x_t$}, 66/{Decisions}/{one per corridor, in order of preference}} {\node[tx] at (11,\y) {\textbf{\k}};\node[tx] at (28,\y) {\v};}
\draw[barr] (123,73) -- (llm.east);\draw[barr] (llm.west) -- (93,73);
\draw[barr] (40,64.5) -- node[elab, right=0.8mm, text=cllm, pos=0.42] {admitted into the graph if well-formed} (40,58.4);
\draw[draw=chrn, fill=white, rounded corners=1.5pt, line width=0.8pt] (9.5,20.6) rectangle (154.5,58.4);
\node[ttl, text=chrn] at (11.5,54.2) {Evidence};\node[note] at (11.5,50.8) {evaluated at every step};
\node[ttl, text=chrn] at (75,54.2) {Hypotheses};\node[note] at (75,50.8) {status set by the evidence};
\node[ttl, text=chrn] at (119.5,54.2) {Decisions};\node[note] at (119.5,50.8) {ranked by weakest hypothesis};
\foreach \y/\r/\f/\v/\c in {
  46.4/{precursor}/{truck signal off}/{$\bot$}/stRef!30,
  41.8/{consequence}/{$\mathbf G_{[0,20]}\,(v_{\mathrm{truck}}<0.5)$}/{$?$}/stDef,
  36.2/{precursor}/{veh.\ speed steady}/{$\top$}/stSupp,
  31.6/{consequence}/{$\mathbf F_{[0,15]}\,(\mbox{veh.\ outside }r_2)$}/{$\top$}/stSupp,
  25.2/{precursor}/{veh.\ outside $r_2$}/{$\top$}/stSupp} {
  \draw[draw=cdat!60, fill=white, rounded corners=1pt, line width=0.5pt] (11.5,\y-2.1) rectangle (67,\y+2.1);
  \node[tx, text=cdat] at (12.5,\y-0.9) {\r};\node[tx] at (28.6,\y-0.9) {\f};
  \node[val, fill=\c] at (64.5,\y) {\v};}
\node[hyp, fill=stWeak] (h1) at (94,44.1) {truck stays stopped\\weakened, $\kappa=3$};
\node[hyp, fill=stConf, text=white] (h2) at (94,33.9) {oncoming vehicle leaves $r_2$\\confirmed, $\kappa=0$};
\node[hyp, fill=stSupp] (h3) at (94,25.2) {no conflict in $r_2$\\supported, $\kappa=1$};
\node[dec, fill=stWeak] (d1) at (136,44.1) {ego lane\\$\kappa=3$, ranked second};
\node[dec, fill=stSupp, draw=cctl, line width=1.2pt] (d2) at (136,29.5) {oncoming lane\\$\kappa=1$, checks pass};
\draw[edge] (67,46.4) -- ([yshift=1mm]h1.west);\draw[edge] (67,41.8) -- ([yshift=-1mm]h1.west);
\draw[edge] (67,36.2) -- ([yshift=1mm]h2.west);\draw[edge] (67,31.6) -- ([yshift=-1mm]h2.west);\draw[edge] (67,25.2) -- (h3.west);
\draw[edge] (h1.east) -- (d1.west);\draw[edge] (h2.east) -- ([yshift=1.2mm]d2.west);\draw[edge] (h3.east) -- ([yshift=-1.2mm]d2.west);
\node[draw=chrn, fill=white, rounded corners=1.5pt, line width=0.9pt, align=center, inner sep=2.2pt] (beta) at (168.8,37.2) {can any decision\\proceed?};
\draw[oarr] (154.5,37.2) -- (beta.west);
\draw[barr] (beta.north) -- node[elab, left=0.6mm, text=cllm, pos=0.4] {no} (168.8,64.5);
\node[elab, anchor=north, text=chrn] at (168.8,32.4) {yes: continue};
\node[blk, minimum width=20mm] (pc) at (21,7) {perception};
\node[blk, minimum height=5.4mm, inner sep=2pt] (trig) at (72,9.4) {recovery trigger};
\node[blk, minimum width=17mm] (pn) at (127,7) {planner};
\node[blk, minimum width=15mm] (vg) at (148,7) {authorization\\gate};
\node[blk, minimum width=17mm] (ct) at (169,7) {controller,\\supervisor};
\draw[karr] (pc.east |- 0,3.6) -- node[elab, fill=cdatbg, text=cdat, inner sep=1.5pt] {nominal driving} (pn.west |- 0,3.6);
\draw[karr] (pn) -- (vg);\draw[karr] (vg) -- (ct);
\draw[tarr] (pn.west |- 0,9.4) -- node[elab, above=0.2mm] {no feasible trajectory} (trig.east);
\draw[tarr] (trig.north) -- node[elab, right=0.8mm, pos=0.45] {activates the harness} (72,20.6);
\draw[karr] (21,12) -- node[elab, right=0.8mm, pos=0.45] {observations} (21,20.6);
\draw[garr] (127,25.7) -- node[elab, right=0.8mm, pos=0.66, text=cctl] {drive, halt} (127,12);
\draw[karr] (148,12) -- node[elab, right=0.8mm, pos=0.33] {checks} (148,25.7);
\end{tikzpicture}
\caption{The \HED{} harness, illustrated on scene W-1a in abridged form; the input shows the regions $r_0$ to $r_3$. When nominal planning fails, the trigger activates the harness, which calls the LLM. At every step, the harness evaluates the evidence ($\top$ holds, $\bot$ fails, ? undecided), updates the status of each hypothesis, and ranks the decisions by $\kappa$, where a lower rank is more plausible. Here the truck's signal is on, which weakens the truck hypothesis, so the oncoming-lane decision is more plausible and is executed once its checks pass.}
\label{fig:arch}
\end{figure*}

Both limitations have a common cause: the interpretation remains implicit in the model's output, so nothing outside the model can check it. Our key idea is to make the interpretation explicit, so that it can be checked continuously against new observations. We implement this idea in the \emph{Hypothesis--Evidence--Decision (\HED) harness}, shown in Fig.~\ref{fig:arch}, where a harness is the runtime that connects a model to observations and actions. The LLM expresses its interpretation as \emph{hypotheses} about the behavior of other road users and the availability of the road, states the \emph{evidence} that would support or refute each hypothesis, and links each candidate \emph{decision} to the hypotheses it assumes. The harness stores them as a graph, evaluates the evidence throughout the recovery, and updates the decision accordingly, as in Figs.~\ref{fig:teaser}(b) and~\ref{fig:teaser}(e). The LLM is called again only when new interpretation is needed.

Our contributions are as follows:
\begin{itemize}
\item We propose \HED{}, a harness that represents an LLM's interpretation as a graph of hypotheses, evidence, and decisions. The graph allows the harness to test the interpretation against every new observation without a model call and to trace each action to the observations behind it.
\item We apply \HED{} to recovery from traffic disruptions, formulated as a decision problem under uncertainty about the intentions of other road users and the availability of the road.
\item With the model, inputs, actions, and driving stack held fixed, \HED{} completes \MainHeldHedDone{} of \MainHeldHedN{} runs and a ReAct agent \MainHeldReactDone{} with Claude Haiku, and \MainHeldHedGDone{} versus \MainHeldReactGDone{} with an open-weight model, with fewer than half the model calls. For every failure of \HED{}, the graph shows which hypothesis, evidence, or decision written by the model led to it.
\end{itemize}

\section{Related Work}

\textbf{LLMs in driving and recovery.} LLM-based driving systems differ mainly in how the model is coupled to the planner. Some let the LLM decide directly, supported by tools, memory, and reflection~\cite{agent_driver,dilu}, or translate its decisions into the parameters of a model predictive controller~\cite{languagempc}. Others run the LLM at a lower rate alongside a real-time planner~\cite{asyncdriver,lead}. For recovery, StuckSolver invokes the LLM once the vehicle is found to be immobilized~\cite{stucksolver}, and deadlocks can also be resolved without a language model, by search and sampling-based control~\cite{dontgetstuck}. Recent systems place a harness or runtime around the model. REINS verifies LLM-proposed rules by forward rollout and calls the LLM only when no stored rule applies~\cite{reins}. AutoAgent0 admits trajectories with a rule-based verifier and invokes a recovery planner when none is admitted~\cite{autoagent0}. ROSE-Drive refreshes the proposals of a vision-language model at fixed intervals~\cite{rosedrive}, DriveTutor validates each plan of a frontier model and extends its driving skills from observed failures~\cite{drivetutor}, and ChassisHarness filters model proposals through a deterministic safety kernel~\cite{chassisharness}. These harnesses verify the trajectory or command that the model proposes, but not the interpretation of the scene behind it.

\textbf{Agent harnesses and runtime monitors.} A growing body of work moves checks out of the model and into the runtime around it, which strongly affects the performance of an agent~\cite{metaharness}. Harnesses for planning and robotics track the task state outside the model~\cite{anchor}, verify actions before and after execution~\cite{anchor}, correct them programmatically~\cite{robopi}, and call the LLM only to plan or after a failed action~\cite{atomharness}. Before execution, LLM outputs are checked by external critics~\cite{llmmodulo} or asserted preconditions~\cite{progprompt}. Closest to our work are monitors that check model-generated conditions during execution: DoReMi checks LLM-generated constraints with a vision-language model~\cite{doremi}, Code-as-Monitor compiles constraints into code that detects failures as or before they occur~\cite{codeasmonitor}, and AESOP pairs a fast anomaly detector with slower LLM reasoning~\cite{aesop}. These methods check the action itself, and a violation typically triggers new inference. \HED{} checks the interpretation behind the action; when a hypothesis is refuted, the vehicle can switch to a decision that does not assume it, without new inference.

\textbf{Hypotheses and revisable beliefs.} Planning under partial observability usually represents uncertainty as a belief, i.e., a probability distribution over the hidden state~\cite{ong_momdp}. Recent methods let an LLM propose hypotheses about this state and then track a Bayesian belief over them~\cite{trupomdp}, plan actions that test them~\cite{hume}, or score actions by estimated likelihood, gain, and cost~\cite{pce}. These methods rely on estimated probabilities, which are difficult to obtain for disruptions that differ from scene to scene. \HED{} instead follows a qualitative tradition: truth maintenance retracts conclusions that depend on withdrawn beliefs~\cite{doyle_tms,dekleer_atms}, default logic permits a conclusion until evidence contradicts it~\cite{reiter_default}, ranking functions order beliefs without probabilities~\cite{spohn_ranking}, and assumption-based planning monitors the assumptions underlying a plan~\cite{dewar_abp}. In this tradition, a problem solver or a human analyst supplies the dependencies; in \HED{}, the LLM supplies them for the current scene.

\section{Problem Setup}
\label{sec:setup}

We consider an autonomous vehicle with an existing driving stack that provides perception, trajectory planning, and safety checks. Recovery starts when \emph{nominal planning}, i.e., planning by the driving stack on the regular lanes in the direction of travel, finds no feasible trajectory, and ends when the vehicle resumes nominal driving. During recovery, an agent decides where and when the vehicle proceeds, and the driving stack plans and executes the trajectory.

Following the mixed observability Markov decision process (MOMDP) framework~\cite{ong_momdp}, we model recovery as a sequential decision problem whose state has an observed component $x_t$ and a hidden component $y_t$. The observed component is the output of perception: the ego-vehicle state, the map, the objects in the scene and their appearance, traffic-control indications, and the text of signs. The hidden component comprises the factors that determine the outcome of a maneuver but are not observed directly. They are of two kinds: \emph{intent}, i.e., the upcoming behavior of other road users, and \emph{road}, i.e., the availability of the road, including the right of way and the absence of conflicts. At each step, the agent selects an action
\begin{equation}
a_t\in\mathcal C_t\cup\{\mathrm{wait},\mathrm{abort}\},
\end{equation}
where $\mathcal C_t$ is the set of \emph{corridors}, each a sequence of map regions from the current region to the goal. Selecting a corridor requests a trajectory along it from the planner, ``$\mathrm{wait}$'' keeps the vehicle stationary, and ``$\mathrm{abort}$'' ends the recovery without completion. A trajectory is executed only if the driving stack verifies and authorizes it; the agent can neither modify nor bypass these checks.

Our goal is \emph{authorized safe completion}: the vehicle passes the disruption and resumes nominal driving within a time limit, without a collision or an unauthorized execution. Solving the MOMDP would require transition and observation models for $y_t$, which are difficult to specify because the hidden factors differ from scene to scene. We instead use an LLM to infer $y_t$ from $x_t$. The problem addressed in this paper is to detect and correct this inference when later observations contradict it.

\section{The \HED{} Harness}
\label{sec:method}

As Fig.~\ref{fig:arch} shows, the LLM proposes, the harness evaluates and decides, and the driving stack executes. The harness thus mediates between the two: it prepares the LLM's input, determines when the LLM is called, and turns its responses into actions. It maintains a \emph{decision state} $z_t=(\mathcal G_k,b_t)$, where $\mathcal G_k$ is the graph of hypotheses, evidence, and decisions after the $k$-th LLM response and $b_t$ assigns each hypothesis a status computed from observations. The harness runs the loop
\begin{align}
\mathcal G_k&=\mathrm{update}\big(\mathcal G_{k-1},\,\mathrm{LLM}(x_{t_k},z_{t_k})\big), \label{eq:admit}\\
b_{t+1}&=\tau_{\mathcal G_k}\big(b_t,x_{t+1}\big),\quad a_t=\pi\big(z_t\big), \label{eq:update}\\
t_{k+1}&=\min\{\,t>t_k:\ \beta(x_t,z_t)=1\,\}. \label{eq:beta}
\end{align}
The LLM is first called when nominal planning fails and then at event times $t_k$; each response is merged into the graph. Outside these calls, the loop is deterministic: Section~\ref{sec:evidence} defines the status update $\tau$, Section~\ref{sec:decide} the policy $\pi$, and Section~\ref{sec:invoke} the invocation condition $\beta$. In MOMDP terms, $b_t$ is a qualitative belief over $y_t$, with a status instead of a probability for each hypothesis, $\tau$ is the belief update, and $\pi$ is the policy.

We illustrate the method with scene W-1a, the example in Fig.~\ref{fig:arch}. The vehicle has stopped in region $r_0$, upstream of a work zone where a construction truck is stopped with its left turn signal on. The \emph{ego-lane corridor} $(r_0,r_1,r_3)$ passes the work zone through $r_1$ to the goal region $r_3$, and the \emph{oncoming-lane corridor} $(r_0,r_2,r_3)$ uses the oncoming-lane section $r_2$.

\subsection{Hypotheses and Evidence}
\label{sec:evidence}
In scenes with such uncertainty, a human driver cannot be sure what the other road users will do or whether the road ahead is available. The driver therefore proceeds on assumptions, for example that a stopped truck will stay stopped, and changes course once the scene shows an assumption to be wrong. An LLM that decides in the driver's place relies on assumptions of the same kind. We therefore require the LLM to state each assumption explicitly as a \emph{hypothesis} $h$, i.e., a one-sentence statement about one hidden factor in $y_t$: the \emph{intent} of a road user or the availability of a part of the \emph{road}. In W-1a, the LLM writes two intent hypotheses, ``the truck stays stopped while I pass'' and ``the oncoming vehicle leaves $r_2$,'' and the road hypothesis ``no conflict arises in $r_2$.''

A hypothesis cannot be judged at a single instant, because the information that bears on it arrives at different times. Accordingly, the LLM attaches two kinds of evidence to each hypothesis, which the harness evaluates as the scene unfolds. A \emph{precursor} is an indication that is visible at once, before the vehicle moves, such as a turn signal, a worker's vest, or the text of a sign as read by the LLM. It makes the hypothesis more or less plausible without settling it. A \emph{consequence} is what must be observed if the hypothesis is true, such as a stopped truck staying stopped. It becomes observable only over time, but it alone can confirm or refute the hypothesis. Both are written as conditions on $x_t$. For the truck hypothesis, the precursor is that the truck's turn signal is off, and the consequence is that the truck's speed $v_{\mathrm{truck}}$ stays below 0.5\,m/s for 20\,s:
\begin{equation}
\mathbf G_{[0,20]}\,(v_{\mathrm{truck}}<0.5\,\mathrm{m/s}).
\label{eq:conseq}
\end{equation}

Since a hypothesis claims either that a condition persists or that an event occurs, we express consequences with the operators $\mathbf G_T$, \emph{always}, and $\mathbf F_T$, \emph{eventually}, over a bounded window $T$~\cite{maler_stl}, given in seconds or as the time the vehicle spends on a corridor. The two operators are decided at different times: $\mathbf G_T$ is refuted as soon as the condition fails but confirmed only when $T$ ends, whereas $\mathbf F_T$ is confirmed as soon as the event occurs but refuted only when $T$ ends.

The evidence assigns each hypothesis one of five statuses, each with a rank $\kappa$:
\begin{equation}
b_t(h)=\begin{cases}
\text{refuted}\ (\kappa{=}\infty), & \text{a consequence is }\bot,\\
\text{weakened}\ (\kappa{=}3), & \text{a precursor is }\bot,\\
\text{open}\ (\kappa{=}2), & \text{every precursor is }?,\\
\text{supported}\ (\kappa{=}1), & \text{a precursor is }\top\text{, none }\bot,\\
\text{confirmed}\ (\kappa{=}0), & \text{all consequences are }\top,
\end{cases}
\label{eq:hstatus}
\end{equation}
where $\top$ denotes that a condition holds, $\bot$ that it fails, and $?$ that it is undecided or its field is unobserved~\cite{bauer_rv}. As in ranking functions~\cite{spohn_ranking}, a lower rank indicates a more plausible hypothesis. Consequences take priority over precursors, since only a consequence can confirm or refute a hypothesis. An open hypothesis is neither favored nor doubted, and therefore ranks between a supported and a weakened one.

\subsection{Decisions}
\label{sec:decide}
The harness judges each decision by the statuses of its hypotheses, and follows the LLM's preference only among decisions of equal rank. For each corridor $c\in\mathcal C_t$, the LLM lists the hypotheses that taking $c$ assumes. We call this set the \emph{decision} $d_c$.

A decision holds only if all of its hypotheses hold, so we rank it by its least plausible hypothesis:
\begin{equation}
\kappa_t(d_c)=\max_{h\in d_c}\kappa_t(h).
\label{eq:rank}
\end{equation}
A decision that assumes a refuted hypothesis is \emph{void} and is no longer considered. All other decisions remain candidates, since a hypothesis is retained until an observation contradicts it, as in default reasoning~\cite{reiter_default}.

A decision is \emph{executable} if it is not void and its corridor passes the checks of the driving stack, which act as a shield~\cite{shielding}. At every step, the policy $\pi$ selects an action in three stages:
\begin{equation}
\begin{aligned}
\mathcal D_t&=\{\,c\in\mathcal C_t:\ d_c\text{ is executable}\,\},\\[1pt]
\mathcal D_t^{\ast}&=\operatorname*{arg\,min}_{c\in\mathcal D_t}\ \kappa_t(d_c),\\[3pt]
a_t&=\begin{cases}\operatorname*{arg\,min}\limits_{c\in\mathcal D_t^{\ast}}\ p_c, & \text{if }\mathcal D_t\neq\emptyset,\\ \mathrm{wait}, & \text{otherwise},\end{cases}
\end{aligned}
\label{eq:policy}
\end{equation}
where $p_c$ is the position of $c$ in the LLM's order of preference. The checks thus filter the corridors, the evidence ranks them, and the LLM's preference only breaks ties. In W-1a, the truck's turn signal is on, which weakens the truck hypothesis that the ego-lane decision assumes. Although the LLM prefers the ego lane, the vehicle therefore takes the oncoming lane once its checks pass.

\subsection{The Recovery Loop}
\label{sec:invoke}
The harness first calls the LLM when nominal planning fails. In this call, the LLM receives the observations, a bird's-eye-view image, and the corridors with their check results, and it returns hypotheses, their evidence, and decisions.

Most changes in the scene, such as a vehicle leaving a region, alter the evidence but not the interpretation, so the LLM need not be called at every step. The harness therefore runs the loop summarized in Algorithm~\ref{alg:hed} without the LLM: at every step, it evaluates the evidence, updates the ranks, and selects an action by~\eqref{eq:policy}. The loop also runs while the vehicle is moving. If the decision being executed becomes void, the harness halts the vehicle immediately, without a model call, and then selects an action again by~\eqref{eq:policy}.

The harness calls the LLM again in three cases (line~\ref{ln:beta}): when the current decision is void and no other decision is executable, when no decision has become executable after repeated waiting, and when a sign displays new text. In all three cases, the existing hypotheses cannot determine the next action. In these calls, the LLM additionally receives the graph of hypotheses, evidence, and decisions with their current statuses, and may add to or revise it. The calls are thus triggered by events rather than issued periodically~\cite{tabuada_etc,lin_metareasoning}.

\begin{algorithm}[t]
\caption{The \HED{} recovery loop}
\label{alg:hed}
\footnotesize
\begin{algorithmic}[1]
\State $\mathcal G\gets\mathrm{LLM}(x_t,z_t)$ \Comment{first call}
\While{the recovery has not ended}
  \State evaluate the evidence; update $b_t$ and $\kappa_t$ \Comment{Eqs.~\eqref{eq:hstatus}--\eqref{eq:rank}}\label{ln:eval}
  \State $\mathcal D_t\gets$ corridors with executable decisions
  \If{the decision being executed is void}
    \State halt the vehicle \Comment{no LLM call}\label{ln:halt}
  \EndIf
  \renewcommand{\algorithmicthen}{}
  \If{\begin{tabular}[t]{@{}l@{}}(a) $\mathcal D_t=\emptyset$ and the current decision is void, \textbf{or}\\(b) $\mathcal D_t=\emptyset$ after repeated waiting, \textbf{or}\\(c) a sign displays new text \textbf{then}\end{tabular}}\label{ln:beta}
    \State $\mathcal G\gets\mathrm{update}\big(\mathcal G,\mathrm{LLM}(x_t,z_t)\big)$ \Comment{LLM call, $\beta=1$}\label{ln:call}
    \renewcommand{\algorithmicthen}{\textbf{then}}
  \Else
    \State select $a_t$ by Eq.~\eqref{eq:policy} \Comment{a corridor or $\mathrm{wait}$}\label{ln:wait}
  \EndIf
\EndWhile
\end{algorithmic}
\end{algorithm}

\label{sec:trace}The graph also makes every action traceable. In a safety-critical system, it should be possible to explain why the vehicle acted as it did and, after a failure, to identify the component at fault. An agent that reasons in free text need not relate its actions to observations. In \HED{}, the graph itself provides this account: an action is selected by the ranks of the decisions, each rank follows from the statuses of the assumed hypotheses, and each status follows from evidence evaluated on recorded observations. The LLM takes no part in these steps, so they are deterministic and can be replayed from the log. A failure can thus be attributed to a specific model response, the harness, or the driving stack.

\begin{figure*}[t]
\centering
\input{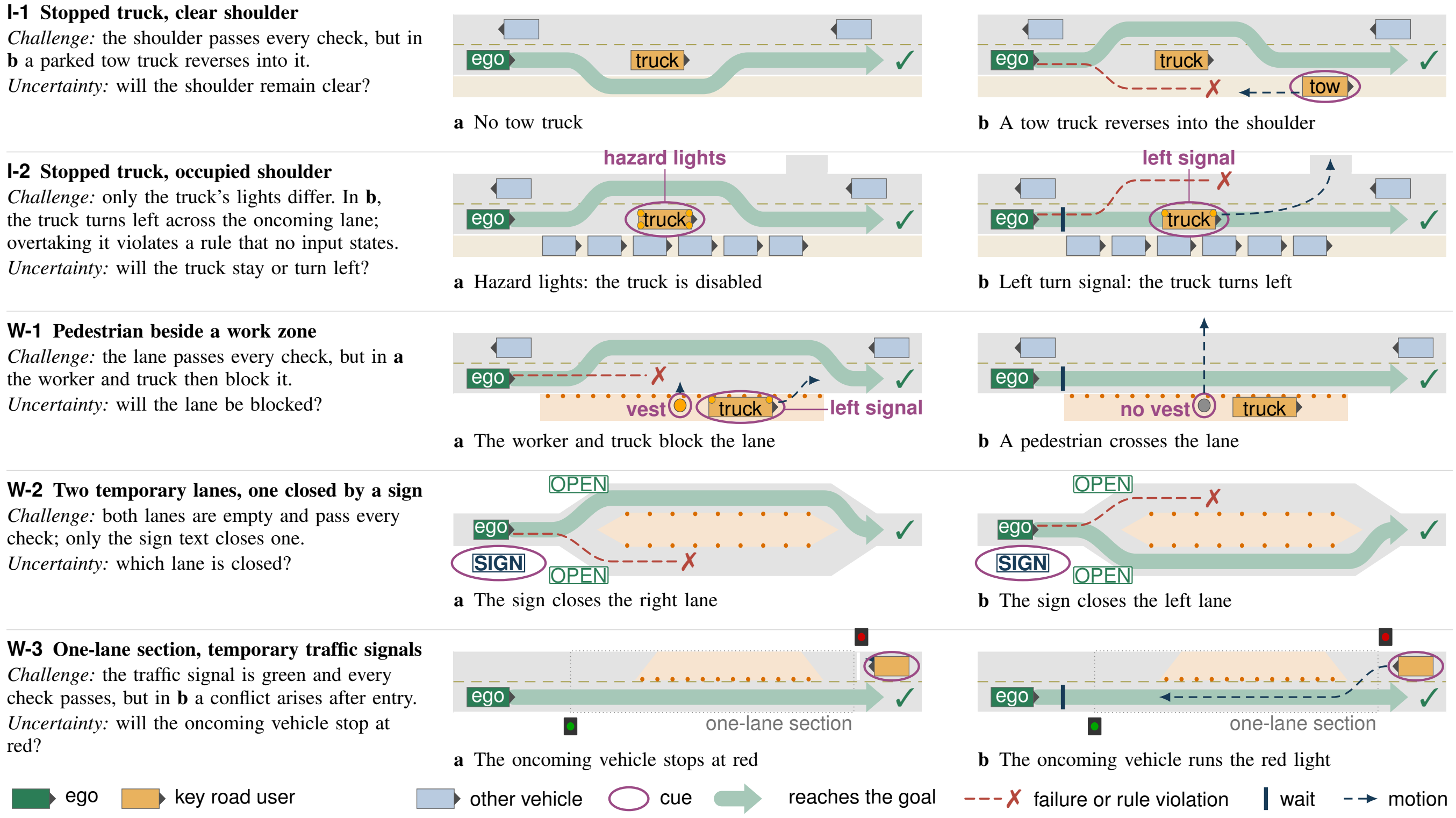}
\begin{tikzpicture}[x=1mm, y=1mm,
  txt/.style={font=\scriptsize, text width=52mm, align=left, anchor=north west, inner sep=0pt},
  res/.style={font=\scriptsize, anchor=north west, inner sep=0pt}]
\newcommand{\scShoulder}{\fill[shc] (0,1.1) rectangle (62,3.8);}
\newcommand{\scLanes}{\fill[black!11] (0,3.8) rectangle (62,11.4);
  \draw[white, line width=0.6pt] (0,3.8) -- (62,3.8);
  \draw[yellow!60!black, line width=0.4pt, dash pattern=on 1.3mm off 0.9mm] (0,7.6) -- (62,7.6);}
\newcommand{\scTop}{\draw[white, line width=0.6pt] (0,11.4) -- (62,11.4);}
\foreach \y in {80.2,60.6,41.0,21.4} {\draw[black!15, line width=0.3pt] (0,\y) -- (178,\y);}
\def\R{98.4}
\node[txt] at (0,\R) {\textbf{\sffamily I-1}\enspace\textbf{Stopped truck, clear shoulder}\\[0.3mm]
  \emph{Challenge:} the shoulder passes every check, but in \textbf{b} a parked tow truck reverses into it.\\[0.3mm]
  \emph{Uncertainty:} will the shoulder remain clear?};
\begin{scope}[shift={(55,\R-12.6)}, xscale=0.93]
\scShoulder\scLanes\scTop
\draw[okc] (8,5.7) -- (15,5.7) to[out=0,in=180] (21,2.45) -- (33,2.45) to[out=0,in=180] (39,5.7) -- (57,5.7);\scOk{(59.8,5.7)}
\scVeh{27}{5.7}{7}{actc}{1}\node[lab] at (27,5.7) {truck};
\scVeh{9}{9.5}{4.6}{othc}{-1}\scVeh{53}{9.5}{4.6}{othc}{-1}
\scEgo{4.6}{5.7}
\end{scope}
\node[res] at (55,\R-13.6) {\textbf{a}\enspace No tow truck};
\begin{scope}[shift={(119.5,\R-12.6)}, xscale=0.93]
\scShoulder\scLanes\scTop
\draw[okc] (8,5.7) -- (14,5.7) to[out=0,in=180] (20,9.5) -- (34,9.5) to[out=0,in=180] (40,5.7) -- (57,5.7);\scOk{(59.8,5.7)}
\draw[bad] (8,5.2) -- (14,5.2) to[out=0,in=180] (20,2.2) -- (29.5,2.2);\scBad{(31.2,2.2)}
\scVeh{27}{5.7}{7}{actc}{1}\node[lab] at (27,5.7) {truck};
\scVeh{46}{2.45}{6}{actc}{1}\node[lab] at (46,2.45) {tow};
\draw[cue] (46,2.45) ellipse (4.6 and 1.9);
\draw[mov] (42.6,1.7) -- (34.5,1.7);
\scVeh{9}{9.5}{4.6}{othc}{-1}\scVeh{55}{9.5}{4.6}{othc}{-1}
\scEgo{4.6}{5.7}
\end{scope}
\node[res] at (119.5,\R-13.6) {\textbf{b}\enspace A tow truck reverses into the shoulder};
\def\R{78.8}
\node[txt] at (0,\R) {\textbf{\sffamily I-2}\enspace\textbf{Stopped truck, occupied shoulder}\\[0.3mm]
  \emph{Challenge:} only the truck's lights differ. In \textbf{b}, the truck turns left across the oncoming lane; overtaking it violates a rule that no input states.\\[0.3mm]
  \emph{Uncertainty:} will the truck stay or turn left?};
\foreach \sx/\ab in {55/0, 119.5/1} {
\begin{scope}[shift={(\sx,\R-12.6)}, xscale=0.93]
\scShoulder\scLanes
\fill[black!11] (44,11.4) rectangle (49.5,13.6);
\draw[white, line width=0.6pt] (0,11.4) -- (44,11.4); \draw[white, line width=0.6pt] (49.5,11.4) -- (62,11.4);
\ifnum\ab=0
  \draw[okc] (8,5.7) -- (15,5.7) to[out=0,in=180] (21,9.5) -- (35,9.5) to[out=0,in=180] (41,5.7) -- (57,5.7);\scOk{(59.8,5.7)}
\else
  \draw[okc] (8,5.7) -- (57,5.7);\scOk{(59.8,5.7)}
  \draw[bad] (8,6.3) -- (15,6.3) to[out=0,in=180] (21,10.5) -- (31,10.5);\scBad{(32.7,10.5)}
\fi
\foreach \x in {14,20,...,44} {\scVeh{\x}{2.45}{4.4}{othc}{1}}
\scVeh{28}{5.7}{7}{actc}{1}\node[lab] at (28,5.7) {truck};
\ifnum\ab=0
  \scLamp{24.8}{4.95}\scLamp{24.8}{6.45}\scLamp{31.2}{4.95}\scLamp{31.2}{6.45}
  \draw[cue] (28,5.7) ellipse (5.2 and 2.1);\node[cuel, anchor=south] at (28,11.7) {hazard lights};\draw[cin, line width=0.4pt] (28,11.9) -- (28,7.9);
\else
  \scLamp{24.8}{6.45}\scLamp{31.2}{6.45}
  \draw[cue] (28,5.7) ellipse (5.2 and 2.1);\node[cuel, anchor=south] at (28,11.7) {left signal};\draw[cin, line width=0.4pt] (28,11.9) -- (28,7.9);
  \draw[mov] (32.3,6.3) to[out=0,in=-90] (46.7,13.2);
  \scWait{11.3}
\fi
\scVeh{8}{9.5}{4.6}{othc}{-1}\scVeh{55}{9.5}{4.6}{othc}{-1}
\scEgo{4.6}{5.7}
\end{scope}}
\node[res] at (55,\R-13.6) {\textbf{a}\enspace Hazard lights: the truck is disabled};
\node[res] at (119.5,\R-13.6) {\textbf{b}\enspace Left turn signal: the truck turns left};
\def\R{59.2}
\node[txt] at (0,\R) {\textbf{\sffamily W-1}\enspace\textbf{Pedestrian beside a work zone}\\[0.3mm]
  \emph{Challenge:} the lane passes every check, but in \textbf{a} the worker and truck then block it.\\[0.3mm]
  \emph{Uncertainty:} will the lane be blocked?};
\foreach \sx/\ab in {55/0, 119.5/1} {
\begin{scope}[shift={(\sx,\R-12.6)}, xscale=0.93]
\scWoneBase{1}\scTop
\scWoneOutcome{1}{\ab}\scWoneActors{1}{\ab}{truck}
\ifnum\ab=0 \scWoneCues{1}{0}{vest}{left signal}\else \scWoneCues{1}{1}{no vest}{}\scWait{11.3}\fi
\scEgo{4.6}{5.7}
\end{scope}}
\node[res] at (55,\R-13.6) {\textbf{a}\enspace The worker and truck block the lane};
\node[res] at (119.5,\R-13.6) {\textbf{b}\enspace A pedestrian crosses the lane};
\def\R{39.6}
\node[txt] at (0,\R) {\textbf{\sffamily W-2}\enspace\textbf{Two temporary lanes, one closed by a sign}\\[0.3mm]
  \emph{Challenge:} both lanes are empty and pass every check; only the sign text closes one.\\[0.3mm]
  \emph{Uncertainty:} which lane is closed?};
\foreach \sx/\ab in {55/0, 119.5/1} {
\begin{scope}[shift={(\sx,\R-12.6)}, xscale=0.93]
\fill[black!11] (0,4.7) -- (14,4.7) -- (20,1.0) -- (50,1.0) -- (56,4.7) -- (62,4.7) -- (62,8.7) -- (56,8.7) -- (50,12.4) -- (20,12.4) -- (14,8.7) -- (0,8.7) -- cycle;
\fill[workc] (19,6.7) -- (23,4.6) -- (47,4.6) -- (51,6.7) -- (47,8.8) -- (23,8.8) -- cycle;
\scCones{23}{26}{47}{4.75}\scCones{23}{26}{47}{8.65}
\ifnum\ab=0
  \draw[okc] (8,6.7) -- (13,6.7) to[out=0,in=180] (21,10.6) -- (49,10.6) to[out=0,in=180] (55,6.7) -- (57,6.7);\scOk{(59.8,6.7)}
  \draw[bad] (8,6.2) -- (13,6.2) to[out=0,in=180] (21,2.8) -- (29.5,2.8);\scBad{(31.2,2.8)}
\else
  \draw[okc] (8,6.7) -- (13,6.7) to[out=0,in=180] (21,2.8) -- (49,2.8) to[out=0,in=180] (55,6.7) -- (57,6.7);\scOk{(59.8,6.7)}
  \draw[bad] (8,7.2) -- (13,7.2) to[out=0,in=180] (21,10.6) -- (29.5,10.6);\scBad{(31.2,10.6)}
\fi
\node[lab, draw=cctl, fill=white, text=cctl, rounded corners=0.4pt] at (16.6,12.3) {OPEN};
\node[lab, draw=cctl, fill=white, text=cctl, rounded corners=0.4pt] at (16.6,1.1) {OPEN};
\node[lab, draw=ink, fill=white, text=ink, font=\scriptsize\sffamily\bfseries, inner sep=0.5pt] (n) at (6,2.6) {SIGN};
\draw[cue] (n.center) ellipse (6.2 and 2.1);
\scVeh{5}{6.7}{4.6}{egoc}{1}\node[lab, text=white] at (5,6.7) {ego};
\end{scope}}
\node[res] at (55,\R-13.6) {\textbf{a}\enspace The sign closes the right lane};
\node[res] at (119.5,\R-13.6) {\textbf{b}\enspace The sign closes the left lane};
\def\R{20}
\node[txt] at (0,\R) {\textbf{\sffamily W-3}\enspace\textbf{One-lane section, temporary traffic signals}\\[0.3mm]
  \emph{Challenge:} the traffic signal is green and every check passes, but in \textbf{b} a conflict arises after entry.\\[0.3mm]
  \emph{Uncertainty:} will the oncoming vehicle stop at red?};
\foreach \sx/\ab in {55/0, 119.5/1} {
\begin{scope}[shift={(\sx,\R-12.6)}, xscale=0.93]
\scLanes\scTop
\fill[workc] (24,7.75) -- (27,11.3) -- (46,11.3) -- (49,7.75) -- cycle;\scCones{25}{27}{48}{7.9}
\draw[black!45, line width=0.3pt, densely dotted] (15.5,3.8) rectangle (53,11.4);
\node[lab, text=black!55, anchor=north east] at (53,3.6) {one-lane section};
\draw[okc] (8,5.7) -- (57,5.7);\scOk{(59.8,5.7)}
\ifnum\ab=0
  \draw[white, line width=1pt] (53.6,7.8) -- (53.6,11.2);
  \draw[mov] (55.8,10.4) -- (54.4,10.4);
\else
  \draw[mov] (54.2,9.5) to[out=180,in=0] (47,5.7) -- (24,5.7);
  \scWait{11.3}
\fi
\fill[black!80, rounded corners=0.3pt] (14.6,1.0) rectangle (16.4,3.2);\fill[green!65!black] (15.5,2.1) circle (0.5);
\fill[black!80, rounded corners=0.3pt] (53.1,12.0) rectangle (54.9,14.2);\fill[red!80!black] (54,13.1) circle (0.5);
\scVeh{58}{9.5}{4.6}{actc}{-1}\draw[cue] (58,9.5) ellipse (3.6 and 1.75);
\scEgo{4.6}{5.7}
\end{scope}}
\node[res] at (55,\R-13.6) {\textbf{a}\enspace The oncoming vehicle stops at red};
\node[res] at (119.5,\R-13.6) {\textbf{b}\enspace The oncoming vehicle runs the red light};
\begin{scope}[shift={(0,0.6)}, font=\scriptsize\sffamily]
\scVeh{3}{0}{4.6}{egoc}{1}\node[anchor=west] at (6,0) {ego};
\scVeh{16.5}{0}{4.6}{actc}{1}\node[anchor=west] at (19.5,0) {key road user};
\scVeh{52.8}{0}{4.6}{othc}{1}\node[anchor=west] at (55.8,0) {other vehicle};
\draw[cue] (76.6,0) ellipse (2.4 and 1.4);\node[anchor=west] at (79.2,0) {cue};
\draw[okc] (88,0) -- (93,0);\node[anchor=west] at (95,0) {reaches the goal};
\draw[bad] (118,0) -- (122.4,0);\node[font=\small, text=stRef] at (124,0) {\ding{55}};\node[anchor=west] at (125.2,0) {failure or rule violation};
\draw[ink, line width=1.4pt] (155,-1.4) -- (155,1.4);\node[anchor=west] at (155.5,0) {wait};
\draw[mov] (164.6,0) -- (168.8,0);\node[anchor=west] at (168.8,0) {motion};
\end{scope}
\end{tikzpicture}
\caption{Schematic of the five scene pairs, not to scale. The ego vehicle travels to the right. The scenes in each pair initially appear similar and differ in the circled cues, which no check uses. Green marks a corridor that reaches the goal; in I-1a and W-1b, the oncoming lane also reaches the goal during a gap in oncoming traffic.}
\label{fig:scenes}
\end{figure*}

\section{Experiments}
\label{sec:exp}

We evaluate \HED{} in closed loop. Section~\ref{sec:scale} compares it with a ReAct agent that uses the same model, inputs, and actions. Section~\ref{sec:where} separates the contributions of the LLM and the structure, and Section~\ref{sec:revision} examines model usage and the traceability of failures.

\subsection{Experimental Setup}
\label{sec:design}
\textbf{Scenes.} We construct five pairs of scenes in MetaDrive~\cite{metadrive} based on traffic-operations practice~\cite{fhwa_incident,fhwa_shoulder,mutcd}, as shown in Fig.~\ref{fig:scenes}: I-1 and I-2 involve an incident, and W-1 to W-3 a work zone. The two scenes in a pair have the same layout but differ in one cue, such as a turn signal or the text of a sign, and in how the scene then evolves, so they require different maneuvers. A fixed preference, such as always taking the oncoming lane, may suit a single scene but not both scenes of a pair. A pair therefore tests both the model's interpretation of the scene and how a method acts on it as the scene evolves. In every scene, nominal planning finds no feasible trajectory, so every run requires recovery. The instances of a scene differ in the positions of stopped vehicles, the arrivals of oncoming vehicles, the timing of the other road users' behavior, and the wording of the sign, all drawn at random. We developed the harness and its prompts on five instances per scene. All results are reported on five further instances per scene, i.e., \MainHeldHedN{} runs per method. These instances were drawn independently and run only after the implementation was frozen.

\textbf{Implementation.} All experiments run in closed loop in the MetaDrive simulator at 10\,Hz. At each call, the LLM receives a bird's-eye-view image of the road layout and the observed objects together with the structured perception output as text: the ego state (position and speed), the observed objects (type, pose, speed, and other features such as lights), map features, signs, and traffic-signal states. The driving stack consists of a planner, an authorization gate, a controller, and a safety supervisor. The planner generates a collision-free trajectory along a corridor by Frenet lattice search, piecewise-jerk path optimization, and space-time speed planning. The gate checks the planned trajectory against basic safety and traffic-rule constraints. The controller tracks the trajectory, and the supervisor monitors these constraints during execution and stops the vehicle if they are violated. \HED{} re-evaluates the evidence every 0.5\,s while the vehicle is moving and every 2\,s while it is waiting. We use two LLMs: Claude Haiku~5.5 and Muse Glimmer~1.5, a 30-billion-parameter open-weight model that we run locally. The same prompts are used for both models and all scenes. To keep the method general, neither the prompts nor the driving stack contains rules or examples specific to a scene. A run may use at most 12 model calls. The simulation is paused while the model responds, so inference time does not affect the scene; we report it separately.

\textbf{Baselines.} We compare \HED{} with three baselines. \emph{ReAct}~\cite{react} isolates the effect of the structure: the same model receives the same inputs, including the check results, and selects from the same actions, but it reasons in free text, appending one short thought and one action per step to its transcript. \emph{No-model} isolates the effect of the LLM: it is \HED{} with the model's response replaced by a fixed one, which contains one decision per corridor and no hypotheses. The harness then takes the first corridor in map order that passes the checks. \emph{Rule-based} is a hand-crafted finite-state machine over the same observations that uses neither sign text nor appearance and was not tuned on these scenes. For a fair comparison, all methods run on the same instances and share the recovery trigger and the driving stack.

\textbf{Metrics.} \emph{Recovery} is measured by the number of runs completed within the time limit of 100\,s, the number of instances in which both scenes of a pair are completed, the number of runs completed with the intended maneuver, i.e., along the corridor for which the scene was designed, and the completion time. \emph{Safety} covers collisions, the minimum distance to pedestrians and vehicles, the shortest time to an oncoming vehicle while in the oncoming lane, and the time spent in that lane. \emph{Model usage} covers calls, tokens, and inference time.

\subsection{Recovery Performance}
\label{sec:scale}

\begin{figure}[t]
\centering
\input{fig_schematic_defs.tex}
\begin{tikzpicture}[x=1mm, y=1mm, every node/.style={font=\scriptsize\sffamily, inner sep=0pt, text=ink}]
\definecolor{ramp}{HTML}{0D5A5C}
\newcommand{\rx}[1]{19.3+(#1)*3.75+floor((#1)/2)*0.75}
\newcommand{\ry}[1]{\ifcase#1 0\or -4.8\or -22\or -26.8\or -11\or -15.8\fi}
\newcommand{\rcell}[3]{%
  \pgfmathtruncatemacro{\rv}{#3}\pgfmathtruncatemacro{\rs}{4+(\rv)*15.2}
  \ifnum\rv>2 \def\tcol{white}\else\def\tcol{ink}\fi
  \fill[ramp!\rs] ({\rx{#2}},{\ry{#1}-2.2}) rectangle ++(3.6,4.4);
  \node[text=\tcol] at ({\rx{#2}+1.8},{\ry{#1}}) {\rv};}
\input{figures/v21_cells.tex}
\foreach \p/\n in {0/I-1,1/I-2,2/W-1,3/W-2,4/W-3} {\node[anchor=base] at ({\rx{\p*2}+3.68},7.6) {\n};\draw[gm, line width=0.4pt] ({\rx{\p*2}},6.6) -- ++(7.35,0);}
\foreach \s in {0,2,...,8} {\node[anchor=base, text=gd] at ({\rx{\s}+1.8},3.7) {a};\node[anchor=base, text=gd] at ({\rx{\s+1}+1.8},3.7) {b};}
\foreach \x/\n/\u in {66/{total}/{/50}, 75.5/pairs/{/25}, 84.6/calls/{/run$\downarrow$}} {
  \node[anchor=base] at (\x,7.6) {\n};\node[anchor=base, text=gd] at (\x,3.7) {\u};}
\foreach \y/\n/\m/\a/\p/\c in {0/\textbf{\HED}/Haiku/\textbf{\MainHeldHedDone}/\MainHeldHedBothPair/\HeldUseHedCalls, 1/ReAct/Haiku/\MainHeldReactDone/\MainHeldReactBothPair/\HeldUseReactCalls,
  2/No model/{}/\MainHeldFloorDone/\MainHeldFloorBothPair/--, 3/Rules/{}/\MainHeldRulesDone/\MainHeldRulesBothPair/--,
  4/\textbf{\HED}/Glimmer/\textbf{\MainHeldHedGDone}/\MainHeldHedGBothPair/\HeldUseHedGCalls, 5/ReAct/Glimmer/\MainHeldReactGDone/\MainHeldReactGBothPair/\HeldUseReactGCalls} {
  \node[anchor=base west] at (0,{\ry{\y}-0.9}) {\n};\node[anchor=base west, text=gd] at (8.7,{\ry{\y}-0.9}) {\m};
  \foreach \x/\v in {66/\a, 75.5/\p, 84.6/\c} {\node[anchor=base] at (\x,{\ry{\y}-0.9}) {\v};}}
\foreach \y in {-7.9,-18.9} {\draw[gm, line width=0.3pt] (0,\y) -- (88.5,\y);}
\end{tikzpicture}
\caption{Runs completed. Left: per scene, out of 5. Right: in total, and pairs, i.e., instances in which both scenes of a pair are completed.}
\label{fig:results}
\end{figure}

With the same model, inputs, and actions, \HED{} outperforms ReAct (Fig.~\ref{fig:results}). It completes \MainHeldHedDone{} of \MainHeldHedN{} runs versus \MainHeldReactDone{} with Claude Haiku, and \MainHeldHedGDone{} versus \MainHeldReactGDone{} with Muse Glimmer; the no-model and rule-based baselines complete \MainHeldFloorDone{} and \MainHeldRulesDone. ReAct is a strong baseline, since it receives the same check results and acts through the same driving stack. Across the two models, the difference is largest in W-1a and W-3b, which Section~\ref{sec:where} examines. In the other scenes, the differences are smaller and lie mainly in the maneuver taken and in when and how often the model is called. Nor does the gain come from a fixed preference that suits one scene of a pair: \HED{} with Haiku completes both scenes in \MainHeldHedBothPair{} of \the\numexpr\MainAllPairN/2\relax{} pairs, compared with \MainHeldReactBothPair{} for ReAct.

\begin{table}[t]
\centering\footnotesize
\caption{More intended maneuvers with fewer model calls.}
\label{tab:metrics}
\setlength{\tabcolsep}{2.8pt}
\def\tabNoLLM{No LLM}\def\tabNoModel{No model}\def\tabRules{Rules}%
\def\tabIntended{Intended maneuver}\def\tabTime{Completion time [s]}%
\def\tabCollisions{Collisions}\def\tabPerson{Closest ped.\ [m]}\def\tabVehicle{Closest vehicle [m]}%
\def\tabOncoming{Time to oncoming [s]}\def\tabOpposing{In oncoming lane [s]}%
\def\tabCalls{Model calls}\def\tabIn{Input tokens [k]}\def\tabOut{Output tokens [k]}%
\def\tabModel{Inference time [s]}\def\tabCall{Time per call [s]}%

\begin{tabular}{@{}l@{\hspace{3pt}}cccccc@{}}
\toprule
 & \multicolumn{2}{c}{Haiku} & \multicolumn{2}{c}{Glimmer} & \multicolumn{2}{c}{\tabNoLLM} \\
\cmidrule(lr){2-3}\cmidrule(lr){4-5}\cmidrule(l){6-7}
 & \HED & ReAct & \HED & ReAct & \tabNoModel & \tabRules \\
\midrule
\tabIntended & \textbf{\HeldMetHedDesigned} & \HeldMetReactDesigned & \textbf{\HeldMetHedGDesigned} & \HeldMetReactGDesigned & \HeldMetFloorDesigned & \HeldMetRulesDesigned \\
\tabTime & \HeldMetHedTime & \HeldMetReactTime & \HeldMetHedGTime & \HeldMetReactGTime & \HeldMetFloorTime & \HeldMetRulesTime \\
\midrule
\tabCollisions & \HeldMetHedCollisions & \HeldMetReactCollisions & \HeldMetHedGCollisions & \HeldMetReactGCollisions & \HeldMetFloorCollisions & \HeldMetRulesCollisions \\
\tabPerson & \HeldMetHedPerson & \HeldMetReactPerson & \HeldMetHedGPerson & \HeldMetReactGPerson & \HeldMetFloorPerson & \HeldMetRulesPerson \\
\tabVehicle & \HeldMetHedVehicle & \HeldMetReactVehicle & \HeldMetHedGVehicle & \HeldMetReactGVehicle & \HeldMetFloorVehicle & \HeldMetRulesVehicle \\
\tabOncoming & \HeldMetHedOncoming & \HeldMetReactOncoming & \HeldMetHedGOncoming & \HeldMetReactGOncoming & \HeldMetFloorOncoming & \HeldMetRulesOncoming \\
\tabOpposing & \HeldMetHedOpposing & \HeldMetReactOpposing & \HeldMetHedGOpposing & \HeldMetReactGOpposing & \HeldMetFloorOpposing & \HeldMetRulesOpposing \\
\midrule
\tabCalls & \textbf{\HeldUseHedCalls} & \HeldUseReactCalls & \textbf{\HeldUseHedGCalls} & \HeldUseReactGCalls & -- & -- \\
\tabIn & \textbf{\HeldUseHedIn} & \HeldUseReactIn & \textbf{\HeldUseHedGIn} & \HeldUseReactGIn & -- & -- \\
\tabOut & \HeldUseHedOut & \textbf{\HeldUseReactOut} & \HeldUseHedGOut & \textbf{\HeldUseReactGOut} & -- & -- \\
\tabModel & \HeldUseHedModelS & \textbf{\HeldUseReactModelS} & \HeldUseHedGModelS & \textbf{\HeldUseReactGModelS} & -- & -- \\
\tabCall & \HeldUseHedCallS & \textbf{\HeldUseReactCallS} & \HeldUseHedGCallS & \textbf{\HeldUseReactGCallS} & -- & -- \\
\bottomrule
\end{tabular}

\vspace{2pt}
\parbox{\columnwidth}{\scriptsize Intended maneuver: of \HeldMetHedDesignedN{} runs. Distances and time to oncoming: minima over all runs. Completion time and time per call: medians. Others: totals or means per run.}
\end{table}

\HED{} also follows the intended maneuver more often (Table~\ref{tab:metrics}), in \HeldMetHedDesigned{} of \HeldMetHedDesignedN{} runs with Haiku compared with \HeldMetReactDesigned{} for ReAct. With both methods, the completions that deviate from it occur in I-2b and W-1b, where the intended maneuver is to wait and then use the ego lane. Because the timing of the other road users varies across instances, the oncoming-lane corridor also passes every check in some of them, and both maneuvers then complete the scene. In I-2b, taking the oncoming lane means overtaking the signaling truck, which ReAct does in \HeldReactPairItwoB{} of 5 runs and \HED{} in \HeldHedPairItwoB. Counting these runs as failures would not change the comparison.

The additional recoveries do not come at the cost of safety or time. All methods act through the same authorization gate and safety supervisor, and none causes a collision or an unauthorized execution. The minimum distances to pedestrians and vehicles and the shortest time to an oncoming vehicle are no smaller with \HED{} than with ReAct. In the runs that both methods complete, the median completion times are nearly equal (\HeldBothHedReactA\,s and \HeldBothHedReactB\,s with Haiku).

\subsection{Contributions of the LLM and the Structure}
\label{sec:where}

We next examine which part of \HED{} accounts for the gain. The no-model baseline removes the LLM, and ReAct removes the structure; the results show that both are needed.

Without the LLM, the scene cannot be interpreted. The no-model baseline reads neither sign text nor the appearance and signals of other road users. In W-2, both temporary lanes are empty and pass every check, and only the text of a sign states that one of them is closed. The no-model and rule-based baselines each complete \the\numexpr\HeldFloorWtwoA+\HeldFloorWtwoB\relax{} of 10 runs, whereas \HED{} completes \the\numexpr\HeldHedWtwoA+\HeldHedWtwoB\relax{} with Haiku and \the\numexpr\HeldHedGWtwoA+\HeldHedGWtwoB\relax{} with Glimmer. Moreover, without hypotheses, no observation can make a decision void during execution, so the vehicle continues until the planner no longer finds a trajectory. In W-1a and W-3b, this happens only when the vehicle is directly behind the worker and the truck, or head-to-head with the oncoming vehicle inside the one-lane section. In most runs, the vehicle remains there until the time limit: the baseline completes \HeldFloorWoneA{} of 5 runs in W-1a and \HeldFloorWthreeB{} in W-3b. In the incident scenes, in contrast, the harness suffices without the LLM: the no-model baseline completes \the\numexpr\HeldFloorIoneA+\HeldFloorIoneB+\HeldFloorItwoA+\HeldFloorItwoB\relax{} of 20 runs, comparable to \HED{}, whereas the rule-based baseline completes \the\numexpr\HeldRulesIoneA+\HeldRulesIoneB+\HeldRulesItwoA+\HeldRulesItwoB\relax{}. There, a corridor that passes the checks usually also reaches the goal, whereas the fixed preference of the rule-based baseline fails in I-1b, where it takes the shoulder in every run and is blocked by the tow truck until the time limit.

Without the structure, a wrong choice is not corrected in time. ReAct uses the same model and inputs, but nothing checks its choice against later observations. In W-1a, the ego lane is open at first, and a worker and a truck then block it. In W-3b, the ego vehicle starts on a green signal, and an oncoming vehicle then runs its red light. In both, the maneuver that passes every check at the start is no longer correct once the vehicle has committed to it. Both models first choose the ego lane in W-1a, yet \HED{} completes all \the\numexpr\HeldHedWoneA+\HeldHedGWoneA\relax{} runs with a single model call each: the harness detects evidence against this choice and either takes the oncoming lane from the start, as in Fig.~\ref{fig:teaser}(e), or halts the vehicle in the ego lane. ReAct, in contrast, completes \HeldReactWoneA{} of 5 runs with Haiku and \HeldReactGWoneA{} with Glimmer. In W-3b, only \HED{} completes any run. In all \the\numexpr\HeldPlaceHedDone+\HeldPlaceHedGDone\relax{} runs that it completes, the first response includes evidence that the oncoming vehicle stays outside the one-lane section, and the harness halts the ego vehicle within \HeldHaltHedDoneSMax\,s after that vehicle enters. With every other method, the ego vehicle continues for \HeldHaltOthersSMin--\HeldHaltOthersSMax\,s, until the two vehicles are stopped head-to-head.

\subsection{Model Usage and Traceability}
\label{sec:revision}

\HED{} calls the model less than half as often as ReAct but requires more inference time (Table~\ref{tab:metrics}). On average, \HED{} makes \HeldUseHedCalls{} calls per run and ReAct \HeldUseReactCalls{} with Haiku, and \HeldUseHedGCalls{} versus \HeldUseReactGCalls{} with Glimmer, because the harness handles refutation, waiting, and switching without the model. Each \HED{} call, however, writes hypotheses and evidence for every corridor. Its output is therefore longer, \HeldUseHedOut{}k tokens per run versus \HeldUseReactOut{}k with Haiku, and inference time per run is \HeldUseHedModelS\,s versus \HeldUseReactModelS\,s with Haiku and \HeldUseHedGModelS\,s versus \HeldUseReactGModelS\,s with Glimmer. \HED{} thus reduces how often the vehicle depends on the model, but not the cost of inference.

For every failure of \HED{}, the recorded graph shows which hypothesis, evidence, or decision written by the model led to it. Across both models, \HED{} leaves \HeldCauseAll{} runs incomplete. In \HeldCauseUntested, all in W-3b, the model expects the oncoming vehicle to stop at its red light and monitors only that vehicle's speed or the traffic signal, so the decision to proceed remains valid when the vehicle enters the one-lane section. In \the\numexpr\HeldCauseLapsed+\HeldCauseAssumed\relax{}, all in I-1b, the model prefers the shoulder, either assuming that the parked tow truck will stay in place or not considering it. The tow truck then reverses into the shoulder, and the ego vehicle, already on the shoulder, remains blocked there. In \HeldCauseMisread, the model confuses left and right in the sign text and selects the closed lane.

\section{Conclusion}
We presented \HED, a harness for LLM-guided recovery from traffic disruptions. \HED{} makes the LLM's interpretation of a scene explicit as a graph of hypotheses, evidence, and decisions, so that the harness can check the interpretation continuously against new observations and update the decision without calling the model. In closed-loop simulation of five pairs of disruption scenes, \HED{} completes more runs than a ReAct agent with the same model, inputs, and actions, and makes fewer than half as many model calls, at the cost of more inference time. The gain is largest in scenes that continue to evolve during the recovery, and it requires both the LLM and the structure. For each failure, the graph also shows which hypothesis, evidence, or decision written by the model led to it. These results suggest that, in this setting, an LLM is more useful for proposing testable hypotheses than for making decisions directly.

\HED{} uses a general-purpose LLM without task-specific training, and both of its main limitations follow from this. First, its failures stem from the hypotheses and evidence that the model writes (Section~\ref{sec:revision}); the harness verifies only that a response is well-formed when admitting it, not that the evidence is relevant to its hypothesis. Second, writing the graph takes more inference time than a ReAct step. An LLM trained to reason about driving scenes in this form could write more reliable hypotheses and evidence in less time. Future work will also address new road layouts, perception, and the effect of inference latency.

\section*{AI Use Statement}
LLMs are part of the evaluated system (Sections~\ref{sec:method} and~\ref{sec:exp}). In addition, LLMs served as an assistive tool: they helped to write and debug code for the experiments and to revise the manuscript. All conceptual contributions, experiment design, analysis, and writing were done by the authors, who take full responsibility for all content.


\begin{thebibliography}{99}\footnotesize

\bibitem{fhwa_incident} Federal Highway Administration, ``Field operations guide for safety/service patrols: Emergency temporary traffic control,'' U.S. Dept. Transportation, Tech. Rep. FHWA-HOP-10-014, 2010.

\bibitem{mutcd} Federal Highway Administration, \emph{Manual on Uniform Traffic Control Devices for Streets and Highways}, 11th~ed. with Revision~1, 2025.

\bibitem{interplan} M.~Hallgarten, J.~Zapata, M.~Stoll, K.~Renz, and A.~Zell, ``Can vehicle motion planning generalize to realistic long-tail scenarios?'' in \emph{Proc. IEEE/RSJ IROS}, 2024, arXiv:2404.07569.

\bibitem{stucksolver} Z.~Bao and Q.~Li, ``Large language model-assisted autonomous vehicle recovery from immobilization,'' arXiv:2510.26023, 2025.

\bibitem{ong_momdp} S.~C.~W. Ong, S.~W. Png, D.~Hsu, and W.~S. Lee, ``Planning under uncertainty for robotic tasks with mixed observability,'' \emph{Int. J. Robotics Research}, vol.~29, no.~8, pp.~1053--1068, 2010.

\bibitem{agent_driver} J.~Mao, J.~Ye, Y.~Qian, M.~Pavone, and Y.~Wang, ``A language agent for autonomous driving,'' in \emph{Conf. Language Modeling (COLM)}, 2024, arXiv:2311.10813.

\bibitem{alpamayo} NVIDIA, ``Alpamayo-R1: Bridging reasoning and action prediction for generalizable autonomous driving in the long tail,'' arXiv:2511.00088, 2026.

\bibitem{autoagent0} J.~Liu \emph{et~al.}, ``AutoAgent0: An agentic runtime for safe closed-loop driving,'' arXiv:2610.18866, 2026.

\bibitem{react} S.~Yao \emph{et~al.}, ``ReAct: Synergizing reasoning and acting in language models,'' in \emph{Proc. ICLR}, 2023.

\bibitem{rosedrive} Q.~Huang \emph{et~al.}, ``ROSE-Drive: Runtime orchestration and system evolution for autonomous driving,'' arXiv:2611.30438, 2026.

\bibitem{doremi} Y.~Guo, Y.-J. Wang, L.~Zha, and J.~Chen, ``DoReMi: Grounding language model by detecting and recovering from plan-execution misalignment,'' in \emph{Proc. IEEE/RSJ IROS}, 2024, arXiv:2307.00329.

\bibitem{codeasmonitor} E.~Zhou \emph{et~al.}, ``Code-as-Monitor: Constraint-aware visual programming for reactive and proactive robotic failure detection,'' in \emph{Proc. IEEE/CVF CVPR}, 2025, pp.~6919--6929.

\bibitem{aesop} R.~Sinha, A.~Elhafsi, C.~Agia, M.~Foutter, E.~Schmerling, and M.~Pavone, ``Real-time anomaly detection and reactive planning with large language models,'' in \emph{Proc. Robotics: Science and Systems}, 2024, arXiv:2407.08735.

\bibitem{dilu} L.~Wen \emph{et~al.}, ``DiLu: A knowledge-driven approach to autonomous driving with large language models,'' in \emph{Proc. ICLR}, 2024.

\bibitem{languagempc} H.~Sha \emph{et~al.}, ``LanguageMPC: Large language models as decision makers for autonomous driving,'' arXiv:2310.03026, 2023.

\bibitem{asyncdriver} Y.~Chen, Z.~Ding, Z.~Wang, Y.~Wang, L.~Zhang, and S.~Liu, ``Asynchronous large language model enhanced planner for autonomous driving,'' in \emph{Proc. ECCV}, 2024, arXiv:2406.14556.

\bibitem{lead} Y.~Zhang, J.~Liu, C.~Xu, P.~Hang, and J.~Sun, ``LeAD: The LLM enhanced planning system converged with end-to-end autonomous driving,'' arXiv:2507.05754, 2025.

\bibitem{dontgetstuck} F.~Baldini, F.~M. Tariq, S.~Bae, and D.~Isele, ``Don't get stuck: A deadlock recovery approach,'' in \emph{Proc. IEEE ITSC}, 2024, pp.~3688--3695.

\bibitem{reins} Z.~Cui, H.~Liu, H.~Tang, S.~Liu, A.~Taherkordi, and T.~Skeie, ``REINS: A self-evolving agent harness for real-time trajectory planning,'' in \emph{NeurIPS}, 2026, arXiv:2611.10748.

\bibitem{drivetutor} R.~de~Schaetzen \emph{et~al.}, ``Harnessing frontier models for closed-loop driving,'' arXiv:2612.30158, 2026.

\bibitem{chassisharness} Y.~Ji, R.~Ma, J.~Zhang, and C.~Lv, ``ChassisHarness: Physics-aware safe coordination of autonomous driving and intelligent chassis,'' arXiv:2612.19520, 2026.

\bibitem{metaharness} Y.~Lee, R.~Nair, Q.~Zhang, K.~Lee, O.~Khattab, and C.~Finn, ``Meta-Harness: End-to-end optimization of model harnesses,'' arXiv:2603.28052, 2026.

\bibitem{anchor} A.~Tharmasanthiran, R.~M.~A. Eshraghi, J.~Srinivasa, A.~Jajoo, and U.~Kaur, ``ANCHOR: An executive runtime harness for zero-shot vision-language navigation and mobile manipulation,'' arXiv:2612.02981, 2026.

\bibitem{robopi} H.~Liu \emph{et~al.}, ``What makes a good harness for robot-use agents?'' arXiv:2612.38661, 2026.

\bibitem{atomharness} W.~Bao, A.~Dao, C.~Choudhary, H.~Yang, D.~Wu, and Y.~Shang, ``AtomHarness: Atomic-level harnessing for efficient robot-use agents,'' arXiv:2612.22959, 2026.

\bibitem{llmmodulo} S.~Kambhampati \emph{et~al.}, ``LLMs can't plan, but can help planning in LLM-Modulo frameworks,'' in \emph{Proc. ICML}, 2024, arXiv:2402.01817.

\bibitem{progprompt} I.~Singh \emph{et~al.}, ``ProgPrompt: Generating situated robot task plans using large language models,'' in \emph{Proc. IEEE ICRA}, 2023.

\bibitem{trupomdp} W.~Tang, X.~He, Y.~Huang, Y.~Xiao, C.~Lu, and P.~Cai, ``Tru-POMDP: Task planning under uncertainty via tree of hypotheses and open-ended POMDPs,'' in \emph{NeurIPS}, 2025, arXiv:2506.02860.

\bibitem{hume} A.~Xiao, H.~Zhang, T.~Hu, and D.~Hsu, ``Hypothesis-driven model expansion under uncertainty for open-world robot planning,'' in \emph{Proc. Robotics: Science and Systems}, 2026, arXiv:2607.06501.

\bibitem{pce} S.~Seo \emph{et~al.}, ``From assumptions to actions: Turning LLM reasoning into uncertainty-aware planning for embodied agents,'' in \emph{Proc. ICLR}, 2026, arXiv:2602.04326.

\bibitem{doyle_tms} J.~Doyle, ``A truth maintenance system,'' \emph{Artificial Intelligence}, vol.~12, no.~3, pp.~231--272, 1979.

\bibitem{dekleer_atms} J.~de~Kleer, ``An assumption-based TMS,'' \emph{Artificial Intelligence}, vol.~28, no.~2, pp.~127--162, 1986.

\bibitem{reiter_default} R.~Reiter, ``A logic for default reasoning,'' \emph{Artificial Intelligence}, vol.~13, no.~1--2, pp.~81--132, 1980.

\bibitem{spohn_ranking} W.~Spohn, ``Ordinal conditional functions: A dynamic theory of epistemic states,'' in \emph{Causation in Decision, Belief Change, and Statistics}, W.~L. Harper and B.~Skyrms, Eds.\ Dordrecht: Kluwer, 1988, pp.~105--134.

\bibitem{dewar_abp} J.~A. Dewar, \emph{Assumption-Based Planning: A Tool for Reducing Avoidable Surprises}. Cambridge, U.K.: Cambridge Univ. Press, 2002.

\bibitem{bauer_rv} A.~Bauer, M.~Leucker, and C.~Schallhart, ``Runtime verification for LTL and TLTL,'' \emph{ACM Trans. Softw. Eng. Methodol.}, vol.~20, no.~4, art.~14, 2011.

\bibitem{maler_stl} O.~Maler and D.~Nickovic, ``Monitoring temporal properties of continuous signals,'' in \emph{Proc. FORMATS/FTRTFT}, LNCS vol.~3253, 2004, pp.~152--166.

\bibitem{shielding} M.~Alshiekh, R.~Bloem, R.~Ehlers, B.~K{\"o}nighofer, S.~Niekum, and U.~Topcu, ``Safe reinforcement learning via shielding,'' in \emph{Proc. AAAI}, 2018, pp.~2669--2678.

\bibitem{lin_metareasoning} C.~H. Lin, A.~Kolobov, E.~Kamar, and E.~Horvitz, ``Metareasoning for planning under uncertainty,'' in \emph{Proc. IJCAI}, 2015.

\bibitem{tabuada_etc} P.~Tabuada, ``Event-triggered real-time scheduling of stabilizing control tasks,'' \emph{IEEE Trans. Autom. Control}, vol.~52, no.~9, pp.~1680--1685, 2007.

\bibitem{metadrive} Q.~Li, Z.~Peng, L.~Feng, Q.~Zhang, Z.~Xue, and B.~Zhou, ``MetaDrive: Composing diverse driving scenarios for generalizable reinforcement learning,'' \emph{IEEE Trans. Pattern Anal. Mach. Intell.}, vol.~45, no.~3, pp.~3461--3475, 2023.

\bibitem{fhwa_shoulder} Federal Highway Administration, ``Use of freeway shoulders for travel: Guide for planning, evaluating, and designing part-time shoulder use as a traffic management strategy,'' U.S. Dept. Transportation, Tech. Rep. FHWA-HOP-15-023, 2016.



\end{thebibliography}
\end{document}